%% file: main.tex
\pdfoutput=1 %

\documentclass[11pt]{article}
\ifdefined\pdfsuppressptexinfo\pdfsuppressptexinfo=-1\fi

\usepackage[preprint]{acl}

\usepackage{times}
\usepackage{latexsym}
\usepackage[T1]{fontenc}
\usepackage[utf8]{inputenc}
\usepackage{microtype}
\usepackage{inconsolata}
\usepackage{graphicx}
\usepackage{subcaption}
\usepackage{booktabs}
\usepackage{etoolbox}
\usepackage{array}   %
\usepackage{multirow}
\usepackage{xcolor}
\usepackage{placeins}   %
\usepackage{tikz}
\usetikzlibrary{arrows.meta,positioning,calc}
\usepackage{amsmath}
\usepackage{amssymb}
\usepackage{mathtools}
\usepackage{amsthm}
\usepackage[capitalize,noabbrev]{cleveref}   %

\newcommand{\nats}{\,nats}
\newcommand{\x}{\ensuremath{\times}}
\newcommand{\figtitle}[1]{\textbf{#1}}   %

\newcommand{\tableformat}{\renewcommand{\arraystretch}{1.22}\setlength{\tabcolsep}{4pt}}
\AtBeginEnvironment{table}{\tableformat}
\AtBeginEnvironment{table*}{\tableformat}

\title{Look It Up:\\A Static Token Table Carries Most of a Routed FFN's Gain}

\author{\textbf{Daniel Zhang}\textsuperscript{\mdseries 1,\textasteriskcentered}\quad
  \textbf{Zheng (Winston) Ma}\textsuperscript{\mdseries 2,\textasteriskcentered}\quad
  \textbf{Jiazhen Chen}\textsuperscript{\mdseries 1} \\
  \textbf{Jiacheng Chen}\textsuperscript{\mdseries 3}\quad
  \textbf{Ali Ghodsi}\textsuperscript{\mdseries 1,\textdagger} \\[4pt]
  \normalsize\textsuperscript{\mdseries 1}Department of Statistics and Actuarial Science, University of Waterloo \\
  \normalsize\textsuperscript{\mdseries 2}Cheriton School of Computer Science, University of Waterloo \\
  \normalsize\textsuperscript{\mdseries 3}School of Mechanical Engineering, Beijing Institute of Technology \\[3pt]
  \small\texttt{\{daniel.zhang1, z43ma, j385chen, ali.ghodsi\}@uwaterloo.ca, jiacheng.ch@outlook.com}}

\begin{document}
\maketitle
\begingroup
\renewcommand{\thefootnote}{\fnsymbol{footnote}}
\footnotetext[1]{Equal contribution.}
\footnotetext[2]{Corresponding author.}
\endgroup

\begin{abstract}
  A language model can use context to choose how many and which groups of
  feed-forward units process each token. How much of the benefit can a new model recover
  if it knows only which groups each token type usually uses?
  We extract a lookup table from a trained router, discard the model weights
  and train a new model with the table fixed.
  On OpenWebText, the table recovers 85\% of the router's reduction in
  validation loss over a 124M-parameter GPT-2 at comparable compute.
  When we exchange rows among tokens of equal width and similar frequency,
  recovery falls to 60\%. Each group runs almost as often as before,
  yet, at our default learning rate, loss rises in all eight paired comparisons at 51M and 124M.
  At 51M, tables also transfer across seeds and corpora.
  These default-rate results suggest that a router learns a reusable pattern of parameter
  sharing, which a new model can use without contextual routing. Whether its value
  lies in sharing within layers or alignment across layers remains open.
\end{abstract}

\input{chapters/introduction}
\input{chapters/problem}
\input{chapters/method}
\input{chapters/setup}
\input{chapters/discussion}
\input{chapters/motivation}
\input{chapters/results}
\input{chapters/transfer}
\input{chapters/conditional}

\input{chapters/literature_review}
\enlargethispage{5pt}
\input{chapters/conclusion}
\input{chapters/limitations}
\section*{Acknowledgments}
\input{chapters/acknowledgments}

\input{chapters/ai_use}

\bibliography{reference}

\clearpage
\appendix
\crefalias{section}{appendix}
\crefalias{subsection}{subappendix}
\raggedbottom   %
\setcounter{dbltopnumber}{3}
\setcounter{topnumber}{3}
\setcounter{totalnumber}{6}
\renewcommand{\dbltopfraction}{0.95}
\renewcommand{\topfraction}{0.95}
\renewcommand{\textfraction}{0.05}
\renewcommand{\floatpagefraction}{0.9}   %
\renewcommand{\dblfloatpagefraction}{0.85}
\makeatletter
\setlength{\@fptop}{0pt}\setlength{\@fpbot}{0pt plus 1fil}
\setlength{\@dblfptop}{0pt}\setlength{\@dblfpbot}{0pt plus 1fil}
\makeatother
\input{chapters/appendix}

\end{document}

%% file: chapters/introduction.tex
\section{Introduction}
\label{sec:intro}

\begin{figure*}[!t]
  \centering
  \includegraphics[width=\textwidth]{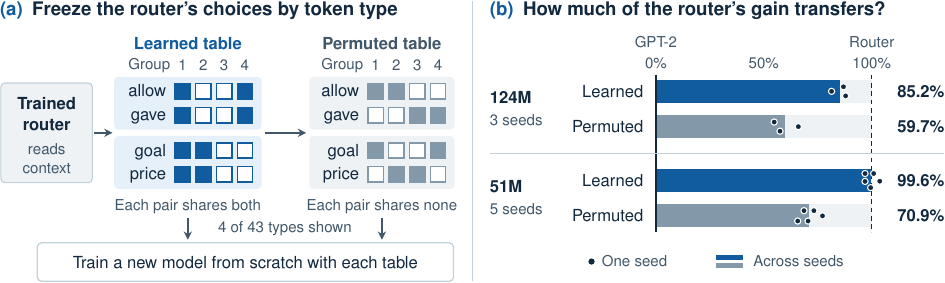}
  \caption{\figtitle{A new model recovers most of the router's gain from a frozen table.}
  (a) Four of 43 token types with the same width and similar frequency in one layer.
  We permute rows within each such set, separately by layer.
  (b) We train a fresh model with each table. Bars give the fraction of the router's
  reduction in OpenWebText loss over GPT-2. Dots show individual seeds (\cref{tab:matched}).
  Reassignment raises loss in all eight pairs at the default learning rate. The first three 51M seeds give the 101\% in \cref{tab:tables}.}
  \label{fig:thesis}
\end{figure*}

In mixture-of-experts (MoE) language models, a jointly trained router chooses
which groups of feed-forward units process each token
\citep{shazeer2017moe,fedus2022switch}. Because it reads the context, the router can
send a token type to different groups. We ask how much of its advantage
a new model can recover from a fixed table keyed by token, and which table
properties matter.

In one layer of a language model we trained, the tokens \emph{allow} and
\emph{gave} use the same two groups of feed-forward units (\cref{fig:thesis}).
When the model learns from an occurrence of \emph{allow}, it can update
both groups that will process \emph{gave}. We can change the assignment so
that each token still uses two groups but the pair shares neither.
The cost stays the same. Does the model learn as well?

We record how often a trained router opens each group for each token type,
then turn these rates into a list of groups for each layer. We discard the
trained weights and train a new model from scratch. The token ID determines
which groups run. Those groups still process the token in context.

Hashing tokens to experts can compete with learned routing \citep{roller2021hash}.
In OpenMoE, token identity predicts routing early in training \citep{xue2024openmoe}.
StableMoE distills its router onto token embeddings and freezes it for the rest of the same run \citep{dai2022stablemoe}.
Grouter, the closest work, also transfers learned routing to new MoEs, but its
frozen router still reads the context and sets continuous expert weights
\citep{xu2026grouter}. Our table keeps only which groups
each token type uses.
We test whether a new model achieves lower loss with the learned table than with
a permuted table that preserves each token's width in every layer.

We study a feed-forward network (FFN) whose width can vary by token, with about two thirds of its parameters active.
The contextual router lowers OpenWebText loss relative to GPT-2 at comparable
training and inference FLOPs from 30M to 774M
(\cref{sec:results_all}). We test table transfer through 350M.

\textbf{Transfer.} At our default learning rate, the table recovers essentially all the gain at 51M
(74\% at a tuned rate) and 76\% in a 51M six-expert top-4 MoE. Recovery is 85\% at 124M and 350M
(two seeds at 350M). Over a full run, the table uses 0.8--1.7\% more
training FLOPs than the router at 124M and 3.3--4.3\% more at 350M
(\cref{sec:dissection}).

\textbf{Assignment.} At the default learning rate, exchanging rows among tokens of equal width and similar
frequency keeps parameters and FLOPs fixed, yet raises loss in all eight pairs at 51M
and 124M and in a separate 124M control. At 124M recovery falls from 85\% to 60\%.
The exchange barely changes group use but can disrupt alignment across layers
(\cref{sec:matched}).

\textbf{Reuse.} Tables transfer across seeds and between OpenWebText and
FineWeb-Edu. At 51M a table built from corpus co-occurrences with router-derived
rarity and depth terms recovers 83\% of the gain (\cref{sec:transfer}).

\textbf{Context.} In an exploratory probe, exchanging gates between occurrences
of the same token hurts an already trained model. A new model can learn to
use fixed gates from the outset (\cref{sec:context}).

%% file: chapters/problem.tex
\section{From a Router to a Token Table}
\label{sec:problem}

We compare three models trained from scratch. Dense GPT-2 sets the loss and
compute baselines \citep{vaswani2017attention,radford2019gpt2,brown2020gpt3}.
The second model learns to route tokens in context. The third inherits only
a table extracted from a donor, by default a router trained with the same
seed in the target setting. Tables from other seeds also work (\cref{sec:transfer}). We compare the cost of each training
run separately. Building a table also requires training the donor and
running it on a sample of text.

%% file: chapters/method.tex
\subsection{Contextual routing}
\label{sec:method}

\begin{figure}[t]
  \centering
  \includegraphics[width=\columnwidth]{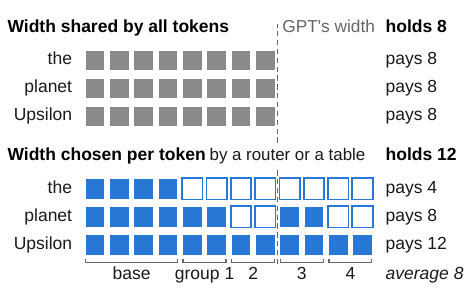}
  \caption{\figtitle{A routed layer can hold 12 units while using eight per token on average.}
  Each row shows one token. Filled squares mark active units.
  In the upper example all tokens use the same eight units. In the lower example each
  uses four to twelve, giving the layer 1.5\x\ as many FFN parameters at the same
  average projection cost.}
  \label{fig:teaser}
\end{figure}

\textbf{Per-token width.} We keep GPT-2's attention, residual stream and embeddings.
The only change is to the FFN, which normally maps $x$ to $W_2\,\phi(W_1 x)$ through $h$
hidden units. We expand it to $m>h$ units. Every token uses the first $b$ units, which we call
the base. A router chooses among $G$ equal groups of additional units
$\mathcal{I}_1,\ldots,\mathcal{I}_G$ for each token, as \cref{fig:teaser} illustrates.
With $W_1 \in \mathbb{R}^{m\times d}$ and $W_2 \in \mathbb{R}^{d\times m}$, the output is
\begin{equation}
\begin{split}
  y = {}& W_2[:, {:}b]\,\phi\big(W_1[{:}b]\,x\big) \\
    & + \textstyle\sum_{g=1}^{G} r_g(x)\, W_2[:, \mathcal{I}_g]\,\phi\big(W_1[\mathcal{I}_g]\,x\big).
\end{split}
  \label{eq:nested}
\end{equation}
We compute a group only when its gate $r_g(x)$ is positive. If the observed open fraction is
$\hat c$, mean active width is $b+\hat c(m-b)$. We target $h$, the width
of GPT-2. By default, $b=h/2$ and $m=3h/2$. Opening two of the four groups on average
(target $c=1/2$) gives us 1.5\x\ as many FFN parameters at the same target projection cost
(\cref{tab:configs}).

\textbf{How the router chooses.} Following ReMoE \citep{wang2025remoe}, we set
$r_g(x)=\mathrm{ReLU}(w_g^\top x)$ without a bias. We penalize the mean gate magnitude
across tokens, groups and layers. After each step, we multiply the $L_1$ coefficient
$\lambda$ by 1.2 if the open fraction exceeds $c$ and divide it by 1.2 if it falls
below $c$. The router can underspend this budget.

We also test a top-$k$ router \citep{raposo2024mod}. During training it ranks positions
together, so later tokens can affect earlier choices. For evaluation we fix a threshold
per layer using ten training batches (\cref{app:router}). At inference both routers use
only the current token and its prefix.

\subsection{Transferring and testing assignments}
\label{sec:analyses}

\textbf{Building the table.} We run the donor's trained ReLU router on 8M training tokens.
For each layer and token type, we estimate how often each group opens. We smooth these
rates toward the layer's mean for each group. One threshold across layers
targets 50\% open groups, weighted by token frequency (\cref{app:table}).
The resulting binary row replaces the gates in \cref{eq:nested}. For the
six-expert MoE we give equal weight to the four most frequently chosen
experts per token type and layer.

\textbf{Changing the assignment.} For each seed we train a fresh model with the learned table and another with
each control (\cref{app:table}). Hash routing chooses groups directly
from the token ID \citep{roller2021hash}. Three further controls retain different parts
of the learned table.

A \emph{frequency shuffle} exchanges rows between tokens of similar frequency, in all layers
at once. A token can gain or lose groups. A \emph{uniform redraw} keeps the
number of groups each token uses in each layer, but picks the groups uniformly at random.

The \emph{matched permutation} combines the two constraints. In each layer, we exchange
rows only among tokens in the same frequency bin that use the same number of groups.
Each token keeps its width, and each group runs almost as often as before.

\textbf{Comparing routers.} We sample 1,561 token pairs within frequency bins. For each pair we measure
the fraction of gates on which the two tokens agree across layers. We correlate these
fractions across models. This lets us compare routers without matching group labels.
We assign each token its most frequent spaCy part-of-speech (POS) tag in the validation
text \citep{honnibal2020spacy} (\cref{app:transfer}).

\subsection{Capacity and compute controls}

\textbf{How many parameters can a token use?}\label{sec:capacity}
Let $S$ contain all projection weights and $S(x)$ those active for token $x$.
The ratio $R=|S|/\mathbb{E}_x|S(x)|$ compares how many weights the model
holds with how many it uses per token. These projections cost about
$2|S(x)|$ FLOPs. Attention scores and value aggregation add further work.

Dense GPT-2 has $R=1$. Routing can raise $R$ even at constant width if tokens
use different subsets \citep{shazeer2017moe,fedus2022switch}. The learned table
and its matched permutation have identical $R$. Holding capacity fixed matters
because loss depends on both parameter count and training tokens
\citep{kaplan2020scaling,hoffmann2022chinchilla}.

\textbf{Width shared by all tokens.} We vary FFN width across layers at fixed parameter
count and FLOPs. The rising profile goes from 0.5\x\ to 1.5\x\ GPT-2's width, following
the direction of OpenELM \citep{mehta2024openelm}. We also test falling and U-shaped
profiles. In a fourth 51M control, we fix the width of each layer for all
tokens at the router's average for that layer. For uniform widths of 0.5--1.5\x,
we adjust the number of training steps to keep the FLOP budget fixed.

\textbf{Other baselines.} One MoE routes each token to one of two experts of GPT-2's
FFN size \citep{shazeer2017moe,fedus2022switch}. A second chooses four of six experts,
each with $h/4$ units \citep{krajewski2024finegrained}. Both target our routed model's FLOPs, and the second also matches its FFN size. Router costs differ slightly. In our routed FFN, the base acts as a shared expert
\citep{rajbhandari2022deepspeedmoe,dai2024deepseekmoe}. In one ablation we remove the base as in ReMoE and
target a two-thirds open fraction (\cref{app:negative}).

We also test two dense controls. One has a 1.5\x\ FFN and trains for fewer steps.
The other gates half the units but computes them all.

%% file: chapters/setup.tex
\subsection{Training and scoring}
\label{sec:setup}

All models share one implementation based on nanoGPT \citep{karpathy2022nanogpt}.
The dense baseline follows the GPT-2 architecture \citep{radford2019gpt2}.
We use AdamW \citep{loshchilov2019adamw}, a cosine schedule and bf16 autocast.

On OpenWebText \citep{gokaslan2019openwebtext}, we train 30M, 51M, 124M, 350M and 774M
models at 20 tokens per GPT-2 parameter. We also train 51M at 40 and 80 tokens per
parameter and 124M for 30k steps (119 tokens per parameter). The default peak learning
rate is $3{\times}10^{-4}$, at which GPT-2 trains stably at 124M (\cref{app:owt}).
At 774M we use $2.5{\times}10^{-4}$.

We repeat the 51M and 124M comparisons on FineWeb-Edu \citep{penedo2024fineweb}
and with LLaMA-style blocks \citep{touvron2023llama}. The latter use RoPE, RMSNorm
and SwiGLU with nearly the same FFN parameter count as GPT-2. We also test a smaller budget on
WikiText-103 \citep{merity2017wikitext} (64M, about 12 tokens per parameter) and a
small corpus, Shakespeare-char \citep{karpathy2015charrnn} (\cref{app:hparams}).

\textbf{Matching compute.} We count matrix multiplication FLOPs following nanoGPT.
A forward pass through GPT-2 124M costs 0.2849\,GFLOPs per token. We count a training
step as three forward passes and include routers and auxiliary passes
where used. We adjust the step count and learning-rate schedule to target GPT-2's
training budget. We also target its inference cost unless noted.

Actual costs depend on how many groups open (\cref{app:router}). Across the five
OpenWebText sizes, routed models use 95.4--100\% of GPT-2's training FLOPs and
97--100.5\% of its inference FLOPs per token. Some other ReLU runs use as little as
90\% of the training budget.

\textbf{Measuring loss.} We select the checkpoint with the lowest 200-batch validation estimate, then score it on the
same validation split in full, in nats per token. We report means over three seeds unless noted. $\Delta$ is the
paired loss difference from GPT-2 (lower is better), and $\pm$ gives the standard
deviation across seeds. We retain runs with gradient spikes, defined as a norm above
10 after step 100.

\textbf{Measuring transfer.} For each seed $s$, let $L_{D,s}$, $L_{R,s}$ and $L_{T,s}$
denote validation losses in nats per token for the dense, routed and table models. We sum the loss reductions across
paired seeds before taking their ratio,
\begin{equation}
  \label{eq:recovery}
  \text{recovery} =
  \frac{\sum_s (L_{D,s}-L_{T,s})}{\sum_s (L_{D,s}-L_{R,s})}.
\end{equation}
Before all but the first 51M runs, we set a tolerance of
0.010\nats\ for the mean gap $D$ (table loss minus router loss).
Where tested, we require a frequency-shuffle penalty of at least 0.010\nats\ (\cref{tab:tables}).
For the matched permutation, our strongest criterion requires a mean penalty
of at least 0.010\nats\ and a positive penalty in every seed (\cref{tab:matched}).

\textbf{Compute multipliers.} How many training FLOPs would GPT-2 need to reach
the routed model's loss? For the OpenWebText comparison across sizes, we fit
$L\propto C^{-\alpha}$ to GPT-2's loss at compute $C$. At each size we multiply
$(L_\text{method}/L_\text{GPT})^{-1/\alpha}$ by the ratio of actual training FLOPs
$C_\text{GPT}/C_\text{method}$. On WikiText-103 we interpolate between five GPT-2
training lengths.

%% file: chapters/discussion.tex
\section{What Transfers from a Router?}
\label{sec:discussion}

\input{chapters/tab_tables}

\subsection{A frozen table recovers most of the gain}
\label{sec:dissection}

At 124M, routing lowers OpenWebText validation loss by 0.062\nats\ per token over
GPT-2. The table recovers 85.2\% of that reduction (\cref{tab:tables}, panel a) using
0.8--1.7\% more training FLOPs than the router (\cref{app:table}). The gap of
0.0091\nats\ narrowly meets our 0.010 tolerance. Without seed 2001 it
rises to 0.0102 (\cref{app:audit}).

At 51M recovery is 101\% over three seeds. At 350M it is 85\% over two
seeds, from reruns without repeated batches. These tables used 3.3--4.3\%
more FLOPs than the routers over full runs, as routers underspend.
\Cref{app:table} estimates the effect.

At 51M recovery reaches 93\% on FineWeb-Edu and 124\% with LLaMA blocks.
Values above 100\% mean that the table model outperformed the router. At a tuned rate ($4.8{\times}10^{-3}$) and in the six-expert MoE the table recovers about
three quarters of the gain. Both gaps exceed our 0.010 tolerance. A router trained from scratch on token embeddings alone recovers 73\% (\cref{app:table}).

\subsection{Which token gets which row?}
\label{sec:matched}

In panel (a) of \cref{tab:tables}, the frequency shuffle raises loss in every seed and
recovers 38--75\% of the gain, compared with 20--39\% for hashing
where we tested it. At 124M and for the MoE, the 95\% interval for the shuffle penalty
includes values below 0.010\nats.

The shuffle can change both the number of groups a token uses and which groups it gets.
Drawing groups at random at each token's original width cuts 51M recovery
from 101\% to 68\%. Loss rises by 0.018\nats\ on average over three seeds.
This redraw changes a group's share of training positions by 8.5 percentage
points on average in absolute terms, versus 0.29 for the frequency shuffle.

\textbf{The matched comparison.} Extra parameters, per-token width or uneven group use
could explain the results so far. The matched permutation controls for all three. It exchanges rows only between tokens of equal width and similar frequency, so paired models have the same parameter count, per-token widths and training FLOPs, and group use moves by about 0.2 percentage points. The learned table still wins all eight comparisons, with a mean penalty of
0.016\nats\ at both sizes (\cref{fig:thesis,tab:matched}). At our default learning rate, which groups a token receives
therefore matters even at fixed width.

At 124M, recovery falls from 85.2\% to 59.7\% over three seeds, and the 95\% $t$ interval of the penalty, $[0.004,0.027]$, includes values below
0.010\nats. A separate 124M control with new model pairs gives a penalty of 0.017 $[0.011,0.022]$ (\cref{app:table}). At 51M, over five seeds (two more than in \cref{tab:tables}), recovery falls from 99.6\% to 70.9\% ($[0.011,0.020]$). In two 51M pairs at a tuned rate, matched minus learned loss is $-0.0004$ and $+0.0016$\nats; our prespecified rule calls the mean, $+0.0006$, not detected (\cref{app:table}).

\textbf{What survives the exchange?} In all eight default-rate pairs,
the permuted table retains more than half the router's gain
(\cref{tab:matched}). Each token keeps its width in every layer, and many tokens also keep their original groups.
Averaged over layers and seeds, masks change at 46.6\% of training
positions at 124M and 49.3\% at 51M. Only about a quarter of gate bits
change. Over the first three 51M seeds, the uniform redraw recovers
68\% versus 36\% for hashing. Because the redraw changes group use,
we cannot apportion the remaining gain between width and assignments left intact.

Reassignment changes both which tokens share groups in a layer and how a token's
choices align across layers. In \cref{tab:matched}, after accounting for width,
adjacent layers' assignments share 36--47\% less information. The effect on loss could come from either change.
The six-expert MoE gives a partial check: every token uses four experts and its frequency shuffle moves whole rows, so sequences of experts across layers stay intact, yet the learned table wins in all three seeds (interval includes zero; \cref{tab:tables,app:table}).

\textbf{Does grammatical category explain the advantage?} Preserving the majority POS tag in
a frequency shuffle beats permuting the tags in all five 51M seeds. The mean benefit,
0.006\nats, falls short of our 0.010 threshold (\cref{app:transfer}).

%% file: chapters/tab_tables.tex
\begin{table*}[t]
  \caption{\figtitle{A frozen table recovers most of the gain in seven settings and transfers across runs.}
  The three \emph{Kept by} columns give percentages of the router's loss reduction over GPT-2.
  The frequency shuffle can change a token's width.
  The matched permutation in \cref{fig:thesis} preserves it. \Cref{app:table} gives the individual runs.}
  \label{tab:tables}
  \centering
  \small
  \setlength{\tabcolsep}{3.1pt}   %
  \begin{tabular}{@{}lccccccc@{}}
    \toprule
    & & Router & \multicolumn{3}{c}{Kept by} & & \\
    \cmidrule(lr){4-6}
    Table $\to$ target & $n$ & $\Delta$ & table & shuffle & hash & $D$ & Control $-$ table \\
    \midrule
    \multicolumn{8}{@{}l}{\emph{(a) A table from a same-seed donor router trained in the target setting}} \\
    OWT 51M$^\ast$ & 3 & $-0.054$ & 101\% & 58\% & 36\% & $0.000$ [$-0.005$, $+0.004$] & $+0.023$ [$+0.012$, $+0.033$] \\
    OWT 124M$^\ddagger$ & 3 & $-0.062$ & 85\% & 57\% & 39\% & $+0.009$ [$+0.002$, $+0.016$] & $+0.017$ [$+0.003$, $+0.032$] \\
    FineWeb-Edu 51M & 3 & $-0.063$ & 93\% & 51\% & -- & $+0.004$ [$-0.002$, $+0.010$] & $+0.026$ [$+0.020$, $+0.032$] \\
    LLaMA blocks, 51M & 3 & $-0.037$ & 124\% & 75\% & -- & $-0.009$ [$-0.015$, $-0.002$] & $+0.018$ [$+0.012$, $+0.024$] \\
    Rate $4.8{\times}10^{-3}$, 51M & 2 & $-0.059$ & 74\%$^\dagger$ & 48\% & -- & $+0.016$ ($+0.014$, $+0.017$) & $+0.015$ ($+0.015$, $+0.015$) \\
    MoE 6 experts top-4, 51M & 3 & $-0.060$ & 76\%$^\dagger$ & 38\% & 20\% & $+0.015$ [$-0.012$, $+0.042$] & $+0.023$ [$-0.011$, $+0.057$] \\
    OWT 350M$^\P$ & 2 & $-0.041$ & 85\% & 58\% & -- & $+0.006$ ($+0.006$, $+0.006$) & $+0.011$ ($+0.012$, $+0.011$) \\
    \midrule
    \multicolumn{8}{@{}l}{\emph{(b) A table from another run, or from corpus statistics}} \\
    Another seed $\to$ OWT 51M$^\ast$ & 2 & $-0.052$ & 100\% & -- & -- & $0.000$ ($+0.004$, $-0.004$) & -- \\
    OWT $\to$ FineWeb-Edu 51M & 3 & $-0.063$ & 94\% & -- & -- & $+0.004$ [$+0.001$, $+0.007$] & -- \\
    FineWeb-Edu $\to$ OWT 51M & 3 & $-0.054$ & 102\% & -- & -- & $-0.001$ [$-0.016$, $+0.014$] & -- \\
    Corpus statistics$^\S$ $\to$ OWT 51M & 3 & $-0.054$ & 83\% & 46\% & -- & $+0.009$ [$-0.005$, $+0.023$] & $+0.020$ [$+0.013$, $+0.027$] \\
    Corpus statistics $\to$ MoE 51M & 3 & $-0.059$ & 59\%$^\dagger$ & 15\% & -- & $+0.024$ [$+0.008$, $+0.041$] & $+0.026$ [$-0.010$, $+0.062$] \\
    \bottomrule
  \end{tabular}
  \par\smallskip
  \begin{minipage}{\textwidth}\small
  Differences are in nats per token, paired by seed. Router $\Delta$ is router minus GPT-2 loss.
  $D$ is table minus router loss. Brackets give 95\% $t$ intervals for three seeds.
  Parentheses give both values for two seeds. $^\dagger$ marks partial recovery (all $D\leq 0.030$); every other
  row has $D\leq 0.010$. Where tested, we require a shuffle penalty $\geq 0.010$.
  $^\ast$Run before the thresholds (\cref{app:audit}).

  OWT denotes OpenWebText. Unless marked, we use 20 tokens per parameter and peak rate $3{\times}10^{-4}$.
  Scored models (GPT-2, router, table and controls) ran on L40S GPUs, except for the MoE in (a) and
  seeds 2001--2002 in the $^\ddagger$ row (A100s). All donors ran on L40S GPUs (\cref{app:table}).
  $^\P$Reruns have no repeated batches.
  The last column compares the shuffle with the table except in the $^\S$ row.
  There we use the stronger control, random group scores with the same
  router-derived rarity and depth terms (47\%).
  \end{minipage}
\end{table*}

%% file: chapters/motivation.tex
\section{What Else Could Explain the Gain?}
\label{sec:results_all}

Even the permuted table recovers 60\% of the gain at 124M. We examine how the routed model spends its compute.

\subsection{Does varying width across layers suffice?}
\label{sec:motivation}\label{sec:shared_owt}\label{sec:profiles}

Adjacent layers often learn similar representations \citep{kornblith2019cka}.
Some models tolerate the removal of entire layers or attention heads
\citep{michel2019sixteen,fan2020layerdrop,men2024shortgpt}.
Could we get the same benefit by moving units from redundant layers to more useful
ones? If every token uses the same units, moving them leaves $R=1$ (\cref{fig:teaser}).

At the default learning rate on OpenWebText, fixing each layer to the
router's average width raises 51M validation loss by 0.003\nats\ relative
to GPT-2. Per-token routing lowers it by 0.054\nats\ (\cref{tab:shared}).
The rising, falling and U-shaped profiles all finish within 0.009\nats\ of
GPT-2 at 51M and trail it by 0.002--0.014\nats\ at 124M
(\cref{fig:worth,tab:shared,tab:owt124}). At 51M the rising profile lowers loss by
0.004\nats\ at the default rate and raises it by 0.032\nats\ at the tuned
rate (\cref{tab:tuned}).

\textbf{Extra parameters and gates.}\label{sec:controls} We widen the dense FFN to match the routed model's parameter count and shorten
training to stay within budget. At the default learning rate, this wider model trails GPT-2 at
both 51M and 124M (\cref{tab:owt51,tab:owt124}). At a tuned rate it recovers less
than half of the 51M routing gain (0.021 versus 0.060\nats, \cref{tab:tuned}).
Gating half the FFN units while computing all of them lowers loss by 0.007\nats.

\subsection{Do harder tokens get more width?}
\label{sec:routing}

One reason to vary compute is to spend more on difficult inputs
\citep{graves2016act,schuster2022calm,raposo2024mod,huang2024harder}.
For the ReLU router, token frequency is a much better predictor of width than either
measure of difficulty we tested.
In the 124M model trained for 30k steps at $6{\times}10^{-4}$, rarer input tokens
receive more width (Spearman correlation with log frequency $-0.62\pm0.03$),
as in \citet{wang2025remoe}.

Width barely tracks surprisal ($+0.02$) or entropy ($-0.03$).
In the 30M--350M runs at 20 tokens per parameter, both are weakly negative ($-0.02$ to $-0.20$; one seed at 124M).
The top-$k$ router does give more width to uncertain predictions (entropy $+0.31$),
but improves WikiText-103 loss less (\cref{fig:routing,tab:wikitext}).

Token identity predicts both routers' decisions well. A table built from half the
validation windows predicts open gates in the other half with AUC 0.90 for ReLU
and 0.94 for top-$k$ (\cref{app:predict}). Token identity also predicts routing in OpenMoE \citep{xue2024openmoe}.

\subsection{Can nearby tokens share a decision?}
\label{sec:granularity}

A table reuses a decision whenever the same token recurs. Could we reuse it for the
next few tokens instead? We let the first token in each chunk choose the groups for
the entire chunk. This keeps routing causal and preserves the parameter count
(\cref{fig:worth,tab:owt51}).

At the default rate, sharing one decision across 16 tokens erases the advantage
over GPT-2 at both 51M and 124M. At 124M the model goes from leading by
0.062\nats\ to trailing by 0.011. Even with a pool four times the size of GPT-2's FFN, the gain falls
from 0.150 to 0.003\nats\ (\cref{tab:owt124}).

At a tuned rate, sharing the first token's decision preserves about a third of
the gain (\cref{tab:tuned}). Other methods route by segment or task \citep{zhong2024lory,kudugunta2021taskmoe}
or encourage similar gates for adjacent tokens \citep{song2025blockffn}.

%% file: chapters/results.tex
\subsection{How general is the gain over GPT-2?}
\label{sec:results}\label{sec:owt}\label{sec:wikitext}

\begin{figure}[t]
  \centering
  \includegraphics[width=\columnwidth]{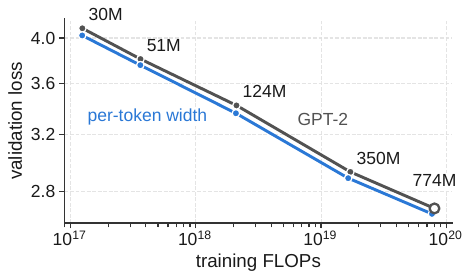}
  \caption{\figtitle{At the same validation loss, we estimate that routing saves
  20--25\% of GPT-2's training FLOPs.} We plot OpenWebText loss against training
  FLOPs at 20 tokens per GPT-2 parameter. Points average three seeds. The hollow marker includes a GPT-2 run that recovered from a gradient
  spike. The fitted exponents are $-0.0654$ for GPT-2 and $-0.0655$ for routing (\cref{tab:owt}).}
  \label{fig:owt_ladder}
\end{figure}

We test table transfer through 350M and compare the contextual router with
dense GPT-2 through 774M. At 20 tokens per parameter, routing lowers OpenWebText
loss in all 15 pairs in \cref{fig:owt_ladder}. Mean improvements range from 0.034 to
0.068\nats\ across the five sizes (\cref{tab:owt}). This token count follows
\citet{hoffmann2022chinchilla}. At the two budgets where we vary model size at
fixed compute, it comes within 0.002\nats\ of the fitted minimum for
both models (\cref{fig:isoflop}).

As models grow, the gap in nats narrows but the estimated compute advantage changes little.
To reach the same loss, GPT-2 would need 1.25--1.33\x\ the training FLOPs of the
routed model. Charging the routed model its full budget gives 1.21--1.32\x.
In practice, our implementation still takes longer per step than GPT-2
(\cref{app:wallclock}).

The advantage persists with 2--6\x\ the training tokens
(\cref{tab:owt}), on FineWeb-Edu, with LLaMA blocks (\cref{tab:robust})
and on WikiText-103 (\cref{app:wikitext}). Routing also leads throughout the
30M--350M learning-rate sweep (\cref{tab:lr}). At each model's best tested rate, the estimated
multiplier ranges from 1.16\x\ to 1.44\x\ (two seeds, \cref{tab:owt}).
The best routed rate at 30M and both at 350M lie at the sweep's upper edge.
Several 350M rates use one seed, and 774M uses one rate.

At 350M and 774M (three seeds each), the contextual router raises zero-shot accuracy on each of
\mbox{HellaSwag}, LAMBADA, PIQA and ARC-Easy, gaining 1.0 and 1.2 points on
average, respectively (\cref{tab:downstream_ladder}). In a retrospective check on the two
350M table seeds, the frozen tables also beat GPT-2 on all four tasks
($+0.84$ against $+1.20$ for the router; \cref{tab:downstream_tables}).

\textbf{Comparison with MoE.}\label{sec:vs_moe}
At the default rate, both MoEs match our routed FFN at 51M and trail it at 124M
on OpenWebText (\cref{tab:owt51,tab:owt124}). The ReMoE variant without
a shared base leads our router by 0.013\nats\ at 51M. The six-expert MoE also trails
at 350M (two seeds, \cref{app:moe350}). At each model's best tested rate, the six-expert MoE
trails by 0.108\nats\ at 51M (two seeds). Its results vary across seeds at
higher rates (\cref{app:moe_lr}). On WikiText-103, the two-expert MoE catches up with longer
training (\cref{tab:wikitext_long}).

%% file: chapters/transfer.tex
\section{How Reusable Are Token Assignments?}
\label{sec:transfer}

\textbf{Agreement across seeds.} Independently trained routers tend to group the same tokens together. For each pair of tokens we measure how often
their gates agree (\cref{sec:analyses}). Across seeds,
these scores correlate at $r=0.69$--$0.89$ from 51M to 774M. Shuffling one table
reduces the correlations to $0.03$--$0.12$. Deeper models give us more gates to
compare. Restricting each comparison to eight layers gives $r=0.54$--$0.80$
(\cref{app:transfer}).

Two tokens that both open many groups can agree by chance. At 51M, subtracting
the agreement expected from each pair's widths still leaves $r=0.59$ over three
seeds. Among lowercase words, gate agreement is 5--10 percentage points higher for
pairs with the same majority POS tag than for pairs with different tags
(\cref{app:transfer}).

\textbf{Moving a table to a new model.} At 51M, a table learned with a different seed recovers
the full gain across two runs (\cref{tab:tables}, panel b). We can also change the training corpus. A table learned on OpenWebText brings a new FineWeb-Edu model within
0.004\nats\ of its own router. In the other direction, the model using the
FineWeb-Edu table finishes 0.001\nats\ ahead of the OpenWebText router.
With layers matched by relative depth, a 30M table recovers 92\% at 51M and 76\% at 124M, but only the first meets our 0.010 tolerance (\cref{app:transfer}).

\textbf{Choosing groups from text.} Can co-occurrences tell us
which tokens should share a group? We cluster tokens by their neighbors
in the first 50M training tokens using positive shifted PMI \citep{levy2014neural}.
We add two patterns observed in trained routers,
a bonus for rare tokens and a U-shaped profile of width across layers. We then threshold the
scores to target 50\% open groups. Building this table requires
no new router training (\cref{app:transfer}).

At 51M on OpenWebText, this table recovers 83\% of the gain. Its mean gap to the
router is 0.009\nats, although only one of three seeds falls within 0.010.
Shuffling the table within frequency bins leaves 46\% of the gain. Replacing context affinities with random scores
while keeping the rarity and depth terms gives 47\%. The corpus table beats
the stronger control by 0.020\nats\ on average and at least 0.018 in every seed.
Both controls also change width.
We therefore attribute the gain to the construction as a whole.

The six-expert MoE always chooses four experts, so we can omit both terms.
Here the corpus table recovers 59\% of the gain and its shuffle 15\%.

\textbf{Corpus scores as a prior.} Adding the full corpus scores to a contextual router's logits at 51M
lowers loss in all three seeds, by 0.018\nats\ on average relative to frequency-shuffled scores
and by 0.015 relative to the router alone (\cref{app:hybrid}).

\subsection{Does a trained model rely on its gates?}
\label{sec:context}

To test whether a trained model depends on its gates \emph{after} training, we probed 360 token types that an automatic tagger labeled as nouns in some prefixes and verbs in others.
We kept the model and each prefix fixed and exchanged pre-ReLU gates at every layer between
two occurrences of the same token (\cref{app:context}). Even when both occurrences
had the same tag, next-token loss at the probed positions rose by
0.232\nats\ at 51M and 0.367 at 124M. Exchanging gates across tags cost a further
0.828 and 1.024\nats, respectively.

The contexts differ in more than grammatical role, and some of the cost may
reflect the model's adaptation to its own gates. In contrast, in the transfer experiment a new model
learns to use its fixed groups from the first training step.

%% file: chapters/conditional.tex
\section{Discussion and Related Work}
\label{sec:discussion_main}\label{sec:conditional}

\textbf{Routing as learned parameter sharing.}\label{sec:law}
In \cref{fig:thesis}, \emph{allow} and \emph{gave} share both their groups in the learned
table and none in the permuted one.
Let $M$ be the binary table for one layer.
The diagonal of $K=MM^\top$ gives each token's width in groups. Entry $K_{ij}$
counts the groups tokens $i$ and $j$ share. The matched permutation $P$ replaces
$K$ with $PKP^\top$ (\cref{app:table}). It preserves the diagonal and the
unweighted distribution of shared-group counts but changes which pairs share groups.

At our default learning rate, we interpret the learned assignment as a reusable inductive bias for parameter sharing. The benefit could come from how tokens
share groups within each layer, how the assignments align across layers, or both (\cref{tab:explanations}).

Specialization on subsets of examples is a long-standing idea in mixtures of experts \citep{jacobs1991adaptive,chen2022towards,dikkala2023routing}.
Even a poor fixed table makes its gates predictable from the token ID.
At 51M, the learned table and its frequency shuffle both carry about 2.73 bits of mutual information with the token per layer, yet they recover 101\% and 58\% of the gain (\cref{app:law}).

%% file: chapters/literature_review.tex
\textbf{Which tokens should share an expert?} \citet{roller2021hash} found that
clustering tokens by a dense model's input embeddings did worse than random hashing.
Spreading each cluster across experts closed the gap. Our learned tables and our
tables built from co-occurrences both beat hashing and frequency shuffles. The
choice of similarity measure may matter. Dense FFN outputs track the learned
groupings more closely than input embeddings do (\cref{app:transfer}).

\textbf{How much routing can we fix?} Token hashing competes with learned routing
in \citet{roller2021hash} but trails it in \citet{clark2022unified}.
DeepSeek-V4 uses hashing in its first layers \citep{deepseek2026v4}.
Grouter argues that a static table is incomplete because it ignores context
and cannot set continuous expert weights \citep[App.~C]{xu2026grouter}. A trained model does rely on its gates: even replacing them with its own table and mean gate weights raises next-token loss at probed positions by 0.35--0.42\nats\ (\cref{app:context}). Yet a new model trained with a binary table recovers most of the gain, plausibly because
the selected groups still read each token in context and the rest of the model adapts to
the table from the start. Grouter
targets faster training of other MoEs, which we do not test.

What a router reads also matters. A router with its own token embeddings can beat
one that reads hidden states \citep{roller2021hash}. Conversely, when hidden
states can adapt, a frozen random router can match a learned one
\citep{fan2024moedesign}. Learned routers can recover latent clusters \citep{dikkala2023routing}.
In language models, expert choices often track part of
speech \citep{antoine2025pos}.

Several models use token identity directly. MoWE assigns words to fixed experts
and beats T5 at similar FLOPs \citep{nogueiradossantos2024mowe}. A lookup layer
that uses frequent token sequences to set the number of embeddings per token
outperforms MoEs at matched sparsity \citep{tseng2026l3}. STEM and Deep Sparse Embedding add
capacity through token or $n$-gram lookups \citep{sadhukhan2026stem,deepseek2026engram}.

\textbf{Conditional computation.} MoEs can add parameters at fixed average compute per token
\citep{lepikhin2021gshard,zhou2022expertchoice}, so model size and compute can scale
separately \citep{clark2022unified,abnar2025sparsity}. Their advantage over dense models
narrows with scale in \citet{artetxe2022efficient} but can grow with more experts, tokens or compute in other studies
\citep{krajewski2024finegrained,tian2025leverage}.
Residual-MoE and DeepSeekMoE include a shared expert, much like our base
\citep{rajbhandari2022deepspeedmoe,dai2024deepseekmoe}. \Cref{app:related} has more.\label{sec:related}

%% file: chapters/conclusion.tex
\section{Conclusion}
\label{sec:conclusion}

On OpenWebText, a new model recovers most of a contextual router's gain from a
frozen binary table: essentially all of it at 51M (74\% at a tuned rate) and 85\% at 124M and 350M, where
the tables used more training FLOPs than the routers. At our default learning rate,
reassigning rows at fixed width, parameters and compute raised loss in all eight pairs,
so the learned assignment matters.

One interpretation, not yet tested directly, is that at our default rate a router helps partly by discovering which
tokens should share parameters. A new model can reuse that pattern without reading the
context, even though an already trained model depends on its own gates.

Grouter transfers a router that reads the input and weights experts. We ask instead
how much routing a sparse model can fix before training and where routing in context still helps.
Frozen donor tables carry most of the gain, and tables built from corpus statistics already keep part of it.

%% file: chapters/limitations.tex
\section*{Limitations}

\begin{enumerate}
\setlength{\itemsep}{2.5pt}
\setlength{\parskip}{0pt}
\item \textbf{Uncertainty.} We select checkpoints and report loss on the
same validation split. At 124M the table clears our 0.010 threshold by
0.0009\nats. Using the A100 replicate for seed 2000 would reverse that
verdict (\cref{app:audit}). The 124M tables also used 0.8--1.7\% more
training FLOPs than the routers. Valued with GPT-2's ladder slope, that
difference would put the gap at about 0.012, above the threshold (\cref{app:table}). We have
not measured the gap at equal compute.
Our intervals summarize variation over
seeds. Two table models share a single donor in the cross-seed test.

\item \textbf{What the controls isolate.} In the eight default-rate pairs of \cref{tab:matched}, the matched permutation leaves
about half the assignments intact and removes 36--47\% of the measured
alignment across layers. We cannot separate alignment from sharing within
layers. Both models in each matched pair use the donor's initialization seed; tables from other seeds transfer, but we have not paired them with matched permutations. The corpus controls also change width. Automatic tags and different
contexts limit the interpretation of the gate exchanges.

\item \textbf{Scale and restarts.} We test tables through 350M. The two
350M pairs recovered 71\% before the rerun and 85\% afterward.
The shuffle penalty rose from 0.0099 to 0.0112\nats.
Both hardware and sampler state changed. At 350M the tables used
3.3--4.3\% more training FLOPs than the routers over the full runs
and 4.3--6.2\% more up to the selected checkpoints (\cref{app:table}).
The same estimate puts the 350M gap at about 0.013 over the full runs
and 0.016 up to the selected checkpoints.
At 774M all three routed runs resumed. Under our replay assumptions, the
mean advantage of 0.0339\nats\ could shift by 0.0018
(\cref{app:audit}). At 1.3B dense GPT-2 diverged at two learning rates.
At a third, lower rate we stopped the run after 81\% of training, when its
gradient norm rose, so the comparison is incomplete (\cref{app:gpt1p3b}).

\item \textbf{Training choices.} The sweep ends at the best tested routed
rate at 30M and both best rates at 350M. Several rates have one seed.
We tested one rate at 774M. The 51M corpus result falls within 0.010
of the router in just one of three seeds. Most table runs use the default rate of
$3{\times}10^{-4}$. At a tuned rate the 51M table retains 74\% of the gain in \cref{tab:tables} (two seeds).
In two matched pairs at that rate, trained on a second cluster, our prespecified rule detects no penalty.
These pairs also differ from the default-rate pairs in their donors and training setup, so we cannot
attribute the difference to the learning rate alone, and two pairs cannot rule out an effect of assignment.
The assignment result, and with it our parameter-sharing interpretation, may depend on training choices.
We have not tested tables at tuned rates beyond 51M. Our unfused router takes more GPU-hours than GPT-2
at the same loss (an estimated 1.08--1.37\x\ on OpenWebText,
\cref{tab:owt_time}).

\item \textbf{Scope.} We study English web text, Wikipedia and
character-level Shakespeare. Downstream, we scored fixed tables only retrospectively, on four zero-shot
tasks: they beat \mbox{GPT-2} in both 350M seeds (\cref{tab:downstream_tables}), but single runs at 124M are too
noisy to separate the models.
We have not tested other languages, instruction tuning or long contexts.
Every table we tested sits in an FFN that uses about two thirds of its
parameters per token. Tables in sparser MoEs are untested.
A descriptive fit of the gain to capacity and token identity missed
both of its prospective predictions (\cref{app:law}).
\end{enumerate}

\section*{Ethical Considerations}

We use four public corpora for language modeling. Shakespeare-char
\citep{karpathy2015charrnn} contains public-domain text.
WikiText-103 \citep{merity2017wikitext} uses CC BY-SA, OpenWebText
\citep{gokaslan2019openwebtext} CC0 for its packaging and FineWeb-Edu
\citep{penedo2024fineweb} ODC-By. Web text may contain offensive or
personal information. We generate no text for public use.

Through December 20 our experiments used about 8,400 GPU-hours on L40S,
A100, H100 and H200 GPUs, plus 28,600 for earlier experiments on FFN
width and their baselines.

%% file: chapters/acknowledgments.tex
We acknowledge computing resources and support provided by the Digital Research Alliance of Canada
(\mbox{alliancecan.ca}), Compute Ontario (\mbox{computeontario.ca}), Calcul Qu\'ebec (\mbox{calculquebec.ca}), Prairies DRI, the
BC DRI Group, the Vector Institute, Amii and Mila. Through the Pan-Canadian AI Compute Environment (PAICE), we
used Killarney (Vector Institute and SciNet), Vulcan (University of Alberta and Amii) and tamIA (Mila and
Calcul Qu\'ebec). We also used Narval and Rorqual (Calcul Qu\'ebec), Nibi (SHARCNET) and Fir (Simon Fraser
University). We acknowledge the support of the Natural Sciences and Engineering Research Council of Canada (NSERC).

%% file: chapters/ai_use.tex
We used AI assistants for literature searches, writing and running experimental
and analysis code, modifying model code and drafting and editing text.
The authors take responsibility for the paper.

%% file: chapters/appendix.tex
\section{Setup, routers and reproducibility}
\label{app:hparams}

\Cref{tab:configs} lists the nested FFN sizes and \cref{tab:hparams} the training settings.

\textbf{Corpora.} We use GPT-2's byte-pair encoding (50,257 types, padded to 50,304 embeddings)
for OpenWebText, FineWeb-Edu and WikiText-103. We add an end marker after each web document and
each nonempty WikiText line.
\begin{itemize}
\setlength{\itemsep}{2.5pt}\setlength{\parskip}{0pt}
\item OpenWebText follows nanoGPT's split. We reserve 0.05\% of documents (4.43M tokens)
for validation and train on the remaining 9.04B tokens.
\item For FineWeb-Edu (sample-10BT), we reserve the first documents of the last file
(10.0M tokens) for validation and train on the other 3.74B tokens.
\item We use the standard WikiText-103 splits. Shakespeare uses characters and nanoGPT's 90/10 split.
\end{itemize}

\textbf{Evaluation.} We choose the checkpoint with the lowest periodic validation estimate and
report its loss on the full validation split. Selection and reporting thus use the same split.
We tag part of speech with spaCy 3.8.18 (English small model, version 3.8.0).
For zero-shot accuracy we reimplement the prompts and metrics of lm-evaluation-harness v0.4
(\cref{tab:downstream_ladder}).

\begin{table*}[tp]
  \caption{\figtitle{The default FFN holds 1.5\x\ GPT's projection weights at the same target projection cost.}
  Pool is the total width per layer and $c$ the target fraction of groups open. Parameter counts include
  tied token embeddings but exclude positional embeddings. The WikiText-103 sweep keeps a 1,024-unit base
  and adds 6, 10 or 14 groups of 512 units at densities of 1/3, 1/5 or 1/7.
  For LLaMA blocks we round $8d/3$ to a multiple of 64 for the dense SwiGLU width $h$
  (1,344 at 51M, 2,048 at 124M). The base has $h/2$ units and the pool $3h/2$.
  Each unit includes its gate row, value row and output column.}
  \label{tab:configs}
  \centering
  \small
  \setlength{\tabcolsep}{3.5pt}
  \begin{tabular}{@{}lcccccc@{}}
    \toprule
    Setting & GPT $h$ & Base $b$ & Pool $m$ & $G$ & $c$ & Params \\
    \midrule
    WikiText-103 & 2048 & 1024 & 3072 & 4 & 1/2 & 76M vs 64M \\
    \quad expansion 2\x / 3\x / 4\x & 2048 & 1024 & 4096 / 6144 / 8192 & 6 / 10 / 14 & 1/3, 1/5, 1/7 & 89M / 114M / 139M \\
    OpenWebText 124M & 3072 & 1536 & 4608 & 4 & 1/2 & 152M vs 124M \\
    OpenWebText 30M & 1536 & 768 & 2304 & 4 & 1/2 & 33M vs 30M \\
    OpenWebText 51M & 2048 & 1024 & 3072 & 4 & 1/2 & 59M vs 51M \\
    OpenWebText 350M & 4096 & 2048 & 6144 & 4 & 1/2 & 454M vs 354M \\
    OpenWebText 774M & 5120 & 2560 & 7680 & 4 & 1/2 & 1008M vs 772M \\
    \bottomrule
  \end{tabular}
\end{table*}

\begin{table*}[tp]
  \caption{\figtitle{Training settings.} We use AdamW (weight decay 0.1), gradient clipping at 1.0,
  cosine decay to 10\% of the peak rate, bf16 autocast, deterministic kernels, tied embeddings and no biases.
  We choose step counts to target the same training FLOPs. The ReLU router targets density 0.5 with
  $\lambda_0=10^{-8}$ and multiplies or divides by 1.2 per update. The top-$k$ router defaults to capacity
  0.5 and recalibrates causal thresholds on training batches before evaluation. Our MoE routes all tokens
  without a capacity factor, uses a bias-free softmax, renormalizes top-$k$ weights for $k>1$ and applies
  the Switch loss to the top choice (weight 0.01), with no $z$-loss. Runs resume from the last saved checkpoint.
  Restarting each GPU's sampler from its seed can repeat earlier batches. We report the fraction
  at risk up to each selected checkpoint (\cref{tab:resumes}). The 350M reruns restore the sampler state (\cref{app:table}).}
  \label{tab:hparams}
  \centering
  \small
  \setlength{\tabcolsep}{5pt}
  \begin{tabular}{@{}lcccc@{}}
    \toprule
    & Shakespeare-char & WikiText-103 & OpenWebText 124M & OpenWebText ladder \\
    \midrule
    Layers / heads / width & 6 / 6 / 384 & 12 / 8 / 512 & 12 / 12 / 768 & below \\
    Context & 256 & 1024 & 1024 & 1024 \\
    Tokens per step & 16,384 & 98,304 & 491,520 & below \\
    GPT steps & 10k & 3k, 8k, 16k, 32k (64k) & 30k & below \\
    Tokens per GPT parameter & 15 (${\sim}$160 epochs) & 12 at 8k steps & 119 at 30k steps & 20 \\
    Warmup steps & 100 & 200 & 2,000 & 10\% of steps \\
    Peak learning rate & $10^{-3}$ & $6{\times}10^{-4}$ & $3{\times}10^{-4}$, $6{\times}10^{-4}$ & $3{\times}10^{-4}$\textsuperscript{*} \\
    Adam $\beta_2$ & 0.99 & 0.95 & 0.95 & 0.95 \\
    Dropout & 0.2 & 0.1 & 0 & 0 \\
    Hardware & 1 L40S & 1 L40S & 8 H100 & 4 L40S\textsuperscript{*} \\
    Nested FFN ($b$ / $m$, groups) & 768 / 2304, 4 & 1024 / 3072, 4 & 1536 / 4608, 4 & $2d$ / $6d$, 4 \\
    \bottomrule
    \multicolumn{5}{@{}l}{\footnotesize $^*$774M: $2.5{\times}10^{-4}$. Seed 2002 at 774M: GPT-2 on 4 A100s, routing on 8 H200s, then 4 A100s (\cref{app:audit}).} \\
  \end{tabular}

  \vspace{8pt}
  \begin{tabular}{@{}lccccc@{}}
    \toprule
    OpenWebText ladder & 30M & 51M & 124M & 350M & 774M \\
    \midrule
    Layers / heads / width & 6 / 6 / 384 & 8 / 8 / 512 & 12 / 12 / 768 & 24 / 16 / 1024 & 36 / 20 / 1280 \\
    Tokens per step & 98,304 & 196,608 & 491,520 & 491,520 & 491,520 \\
    GPT steps & 6,091 & 5,181 & 5,029 & 14,386 & 31,424 \\
    \bottomrule
  \end{tabular}
\end{table*}

\subsection{Routers}
\label{app:router}

\textbf{Top-$k$ router.} A bias-free linear layer scores each normalized FFN input, $s=w_\ell^\top x$.
All tokens use the base. During training the $k=\mathrm{round}(c_\ell N)$ highest-scoring positions among the
$N$ tokens in each device's microbatch also receive the full extension (the $m-b$ units beyond the base), scaled by the sigmoid of their
score. The target fraction $c_\ell$ defaults to 0.5. This ranking can depend on later tokens. For causal
evaluation we average each layer's $k$th-highest score over ten training batches to fix a threshold
$\tau_\ell$. A position receives the same sigmoid-scaled extension if $s>\tau_\ell$, so the realized
fraction can differ from $c_\ell$.

\textbf{ReLU router.} We adapt ReMoE \citep{wang2025remoe} by omitting its load-balancing
weights and averaging the $L_1$ penalty over groups as well as tokens and layers. The adaptive
coefficient absorbs the constant factor. After each update we compare the fraction of open
groups across all devices with the target. At equality we leave the coefficient unchanged.

\textbf{How closely do we match the FLOP budget?} The penalty discourages opening too many
groups. When too few open, decreasing $\lambda$ removes that pressure without directly rewarding
more openings. In the 30k-step OpenWebText 124M runs at $3{\times}10^{-4}$, the fraction first
overshoots 0.5 about a third of the way through training. The penalty then keeps it near target.
At 8k steps on WikiText-103 the standard router's open fraction ends near 0.41 with negligible $\lambda$, using 96.5\%
of budget on average; the variant without a base ends near 0.52 and uses 91.0\%.

In the shorter OpenWebText runs, $\lambda$ becomes negligible while fewer than half the groups
are open. The fraction reaches 0.49--0.53 at 30M--124M and 0.44--0.47 at 350M and 774M.
The resulting models use 0.97--1.005\x\ GPT-2's inference FLOPs and 95.4--100\% of its training budget.

\section{Frozen token tables: construction and controls}
\label{app:table}

\textbf{Building the table.} For the ReLU models in \cref{tab:tables}, we count how often
each group opens for each token type in sampled training windows. Suppose a group opens $a$ times
in $n$ occurrences of a type, and its overall open rate in that layer is $\mu$. We estimate
the type's rate as $(a+4\mu)/(n+4)$. Unseen types receive the group mean.

We sort the rates across all layers and groups, highest first, weighting each type by its frequency.
The cutoff is the first rate at which cumulative weight reaches the target fraction of 0.5.
We include all ties. Individual layers can differ in density, and the trained router's measured
rate can differ from the target.

\textbf{Training a fresh model.} For each OpenWebText 51M router we train a new model from
scratch with the same seed. Only the table transfers (\cref{fig:thesis}). Both models in each matched pair use the donor's initialization seed. Tables from another seed and from a 30M donor also transfer (\cref{app:transfer}). The training budget
covers the recipient. Donor training and extraction cost extra. At the default rate, the table's loss difference from
GPT-2 is $-0.054 \pm 0.007$, within 0.0022 of the router in each of the three seeds (\cref{tab:owt51}).
\Cref{app:transfer} examines tables from other runs and from corpus statistics.

\textbf{Donors and GPUs.} In \cref{tab:tables}, panel (a), each table comes from a donor router
trained in the target setting with the recipient's seed. These donors all trained on L40S GPUs.
For the 124M tables of seeds 2001 and 2002 and all three MoE tables, the GPT-2 references, scored
routers and recipients ran on A100s. The scored router there repeats the donor's configuration and
seed on a different GPU type. In every other case the donor is itself the scored router.

\begingroup\clubpenalty=10000 %
\textbf{Controls.} We shuffle whole rows across types of similar frequency, using the same permutation
in all layers and for all three seeds. This preserves the count of each mask in each bin.
Individual token widths and frequency-weighted group use can change. For hash routing we draw
each gate once per token type and layer, with probability 1/2 of opening.\par\endgroup

The shuffle trails the learned table by 0.021, 0.028 and 0.020 across seeds. Its loss difference
from GPT-2 is $-0.031 \pm 0.012$, compared with $-0.019$ for hash routing. Both learned and shuffled
tables carry about 2.73 bits of mutual information with the token per layer, compared with 1.76 for the router and
3.14 for hash routing (\cref{app:law}). The number of bits alone cannot explain the gain.

\citet{roller2021hash} found that hashing tokens by clusters of a dense model's embeddings underperformed a random
hash. Spreading each cluster across experts restored performance, leading them to suggest that similar tokens
should go to different experts. Their clusters reflect embedding similarity at one top-1 expert layer.
We compare assignments at every layer over three seeds at the same target density.

\textbf{A control that keeps each token's width (the uniform redraw).} A frequency shuffle can change how many
groups a token opens. To test whether width alone explains the gain, we start from each default-rate 51M seed's learned table
and keep the number of groups each token opens in each layer. We select that many of the 4 groups uniformly
at random, independently for each token and layer, with one draw per seed. This preserves per-token width,
per-layer density and FLOPs. Most changes occur in the last six layers because the first layer opens most groups and the second
opens few. Of the patterns that can change (one to three open groups), 78\% do.

On the same L40S GPUs as the learned tables, the uniform redraw gains $-0.036 \pm 0.006$.
It retains 68\% of the router's gain, compared with 58\% for the shuffle. It trails the learned table by
0.015, 0.013 and 0.026 (mean 0.018, 95\% $t$ interval $[+0.001, +0.035]$). The gap in each seed exceeds
the 0.010 threshold we set before these runs.

\textbf{How group use changes.} For each group in each layer, we measure the fraction of OpenWebText
training positions at which the token opens that group. We average the absolute change from the learned table
over groups, layers and seeds. On the same three seeds, group use changes by 8.5 percentage points under the
uniform redraw and 0.29 under the frequency shuffle. In the retrospective five-seed analysis, the changes
are 8.9 and 0.30 points. The uniform redraw also narrows the five-seed mean gap between the most and least
used groups in a layer from 25.6 points to 8.0. Both controls change which tokens share groups and how often
the groups are used. We cannot apportion the loss gap between these effects. The next control holds group use
nearly fixed.

\textbf{Matching width and frequency.} In each layer, we bin token types by frequency rank on the full training split (ranks start at zero in order of decreasing count; a bin starting at rank $s$ holds the next $\max(4,\lfloor s/8\rfloor)$ types, and types unseen in training form their own bins). Within each bin, types that open the same number of groups form a cell.
We sort each cell by mask, break ties at random and rotate the masks by the count of the most common
mask. This matched permutation changes as many types as possible while preserving each token's
width, each layer's density and the mask counts in each cell.

Let $M \in \{0,1\}^{V \times G}$ record which of $G$ optional groups each of $V$ token types opens
in one layer. The diagonal of $K=MM^\top$ gives each type's width in groups.
The entry $K_{ij}$ counts the groups shared by types $i$ and $j$. For a permutation matrix $P$
acting within cells, the new table is $M'=PM$. Hence
\begin{equation}
  K'=M'M'^\top=(PM)(PM)^\top=PKP^\top.
  \label{eq:matched-overlap}
\end{equation}
The diagonal stays fixed because all types in a cell have the same width. The off-diagonal
counts move between pairs, preserving their unweighted distribution. Frequency-weighted counts
can change within a bin. A pair's total across layers can also change because each layer has its own $P$.

In the eight default-rate pairs of \cref{tab:matched}, group use changes by 0.14--0.24 percentage points on average per run, with a maximum of 0.92 points for
one group in one layer. Across training positions and layers, 42--53\% of masks change. Another 11--15\%
fall in cells containing a single type, so their masks cannot change in that layer (\cref{tab:matched}).

Independent permutations across layers can disrupt how a token's masks align across layers. We measure
alignment by the mutual information between masks in adjacent layers conditional on both widths, weighted
by training frequency and averaged over layer pairs. Across \cref{tab:matched}'s eight pairs, the permutation cuts this mean by 36--47\%.
The frequency shuffle moves whole rows and changes alignment by less than 1.3\% in either direction.

Could one permutation preserve complete sequences of masks? In a retrospective check, we kept
the same frequency bins and required the full vector of widths to match. A token's mask can
then change at a layer only if another type in its cell has a different mask there.
Even counting every such possibility, under 0.58\% of training positions across layers could
change in any 124M seed and 2.7--4.5\% in the five 51M seeds. A common permutation would
therefore change few assignments under these constraints.

At the default rate, we prespecified 124M (3 seeds) as primary and 51M (5 seeds) as secondary. Each comparison matches
the reference seed, batch settings and GPU type. The first three 51M references used an earlier trainer
version. Short replays of all eight references reproduced the step-0 evaluation and all logged losses
and gradient norms through step 90 to printed precision.

We measure the penalty as the increase in loss over the learned table. At each size our strongest criterion
requires a mean penalty of at least 0.010\nats\ and a positive penalty in every seed. Both comparisons meet it.
At 124M the mean penalty is 0.0157 (paired 95\% $t$ interval $[0.0040, 0.0274]$), so effects below 0.010
remain plausible. The matched table retains 60\% of the router's gain, the learned table 85\% and the
frequency shuffle 57\%. At 51M the mean penalty is 0.0157 ($[0.0112, 0.0201]$). Across the same five seeds
the matched table retains 71\%, the learned table 99.6\% and the uniform redraw 66\%.

The matched permutation tests assignments within layers and their alignment across layers jointly.
At 51M we prespecified an extrapolation based on the fraction of gate bits changed. Assuming group use had
no effect, this gave a descriptive benchmark of 0.014, below the observed mean penalty. The uniform redraw
trails the matched table by 0.0027 ($[-0.0036, +0.0090]$). These comparisons cannot quantify a separate
contribution from group use.

A second 124M control trains new pairs of models from the same donor tables. In each layer it applies one random
cycle within cells of equal width and frequency-rank bin that agree on whether the type occurs in the first 50M
training tokens, changing about 38\% of frequency-weighted assignments. At the selected checkpoints the matched
table trails the learned table by 0.0143, 0.0186 and 0.0168 (mean 0.0166, SD 0.0022, descriptive paired 95\% $t$
interval $[0.0111, 0.0220]$), which meets the same criterion. At the final step the mean is 0.0164 ($[0.0106, 0.0223]$).
This control was prespecified separately, so it is excluded from the estimates above. Our intervals describe
variation across paired runs, each with one permutation, not across alternative permutations of one donor;
this second construction gives a similar penalty.

\textbf{Tuned learning rate.} We prespecified a further 51M comparison at the tuned peak rate $4.8{\times}10^{-3}$ of \cref{tab:tuned},
with seeds 2000 and 2001, whose donor routers were trained at that rate. The matched tables use \cref{tab:matched}'s mask rotation.
They change 40 and 44\% of masks and 20 and 23\% of gate bits, against 49 and 26\% on average in the five default-rate
51M seeds, and remove 47 and 50\% of the cross-layer alignment, against 36--47\% in \cref{tab:matched}. Group use changes
by 0.14 and 0.22 percentage points on average. Queue delays moved both models of each pair to a second cluster with the
same GPU type. Before any run of this test started, we fixed the move and the rule for selecting runs: for each seed, a
complete four-GPU pair if one finished by our results cut-off, otherwise a complete two-GPU pair. No four-GPU run finished
by the cut-off. All four selected runs used two GPUs. This changed the sampled batches but preserved the global
batch size. The learned-table runs reproduced the first cluster's step-0 evaluation to printed precision.

Matched minus learned loss is $-0.0004$ and $+0.0016$\nats\ (mean $+0.0006$). Our rule calls a mean strictly between
$-0.005$ and $+0.005$ not detected, so at this rate we do not detect the penalty seen at the default rate. In-training
validation estimates at steps 4,500--5,180 give differences from $-0.0017$ to $+0.0023$. Two pairs cannot show that
assignment has no effect at this rate, or that width alone suffices. These pairs also differ from the default-rate pairs
in their donors and training setup, so we cannot attribute the difference to the learning rate alone. At this rate the
frequency shuffle, which can also change widths, still trails the learned table by 0.015\nats\ on the first cluster
(\cref{tab:tables}); we do not split that cost between width and assignment.

The second cluster's learned-table losses (3.4522 and 3.4460) exceed the first cluster's (3.4413 and 3.4403) by
0.011 and 0.006\nats, respectively. All four new runs selected their checkpoints at step 5,000, whereas both
original learned-table runs selected the final step. Within the first cluster the table retains 74\% of the gain (\cref{tab:tables}).
Measured against that cluster's GPT-2 and router runs, the second cluster's learned and matched tables retain 59\% and
58\%; only these two ratios cross clusters, and they are descriptive.

\begin{table*}[tp]
  \caption{\figtitle{At the default learning rate, with fixed token widths and nearly matched group use, the learned table beats the
  permuted table in every seed.} In each layer, masks move among types of equal width in the same frequency bin
  (\cref{app:table}). $D_{\mathrm{match}}$ is matched minus learned full-validation loss at each run's best
  checkpoint. We report the paired mean, sample SD and 95\% $t$ interval. Kept is the share of the router's
  gain over GPT-2 using each seed's GPT-2 and router runs (aggregate from summed gains, as in \cref{tab:tables}).
  Changed gives the fractions of masks and gate bits changed over training positions and layers. Group use
  is the mean absolute change in each group's share of training positions. Cross-layer gives the reduction
  in conditional mutual information between adjacent masks. Singleton gives the share of token--layer
  occurrences in single-type cells. Each run used its reference's GPU type and realized training FLOPs
  ($3.63{\times}10^{17}$ at 51M and $2.11{\times}10^{18}$ at 124M). Median step times on L40S GPUs were
  0.48--0.49\,s at 51M and 1.84\,s at 124M. On A100 GPUs the 124M references for seeds 2001 and 2002 took
  5.19 and 2.81\,s per step, respectively, versus 1.61\,s for both matched runs. GPU-hours are summed
  in the mean rows. Two further 51M pairs at a tuned rate are reported in the text of \cref{app:table}.}
  \label{tab:matched}
  \centering
  \small
  \setlength{\tabcolsep}{4pt}
  \begin{tabular}{@{}llccccccccc@{}}
    \toprule
    & & & \multicolumn{2}{c}{Kept} & \multicolumn{2}{c}{Changed (\%)} & Group use & Cross-layer & Singleton & \\
    \cmidrule(lr){4-5} \cmidrule(lr){6-7}
    Size & Seed & $D_{\mathrm{match}}$ & matched & table & masks & bits & (pp) & removed (\%) & (\%) & GPU-h \\
    \midrule
    124M & 2000 & $+0.0103$ & 66.0\% & 81.4\% & 51.1 & 27.1 & 0.24 & 45 & 13.3 & 11.4 \\
     & 2001 & $+0.0186$ & 54.8\% & 87.9\% & 42.0 & 22.3 & 0.14 & 44 & 11.9 & 10.2 \\
     & 2002 & $+0.0182$ & 57.5\% & 86.9\% & 46.7 & 24.7 & 0.21 & 47 & 14.7 & 10.1 \\
    \multicolumn{2}{@{}l}{Mean, 3 seeds} & $+0.0157 \pm 0.0047$ & 59.7\% & 85.2\% & 46.6 & 24.7 & 0.20 & 46 & 13.3 & 31.6 \\
    \multicolumn{2}{@{}l}{95\% $t$ interval} & [$+0.0040$, $+0.0274$] & & & & & & & & \\
    \midrule
    51M & 2000 & $+0.0186$ & 68.6\% & 100.9\% & 42.3 & 22.0 & 0.18 & 42 & 15.0 & 3.6 \\
     & 2001 & $+0.0124$ & 70.5\% & 96.9\% & 53.2 & 27.9 & 0.22 & 36 & 11.1 & 3.7 \\
     & 2002 & $+0.0172$ & 73.2\% & 103.7\% & 48.6 & 25.3 & 0.19 & 43 & 15.4 & 3.5 \\
     & 2003 & $+0.0113$ & 77.2\% & 99.5\% & 50.1 & 27.1 & 0.14 & 41 & 11.6 & 3.6 \\
     & 2004 & $+0.0189$ & 65.7\% & 96.9\% & 52.1 & 27.5 & 0.19 & 45 & 12.3 & 3.6 \\
    \multicolumn{2}{@{}l}{Mean, 5 seeds} & $+0.0157 \pm 0.0036$ & 70.9\% & 99.6\% & 49.3 & 26.0 & 0.18 & 41 & 13.1 & 18.0 \\
    \multicolumn{2}{@{}l}{95\% $t$ interval} & [$+0.0112$, $+0.0201$] & & & & & & & & \\
    \bottomrule
  \end{tabular}
\end{table*}

\textbf{Competing explanations.} \Cref{tab:explanations} pairs each explanation of the routed FFN's gain with
its prediction and the relevant test. The tests overlap. The matched permutation measures how much of the gain
survives at fixed width and nearly matched group use. Transfers across runs and corpora
(\cref{app:transfer}) test whether other models can reuse an assignment.

\begin{table*}[tp]
  \caption{\figtitle{Which explanations fit the evidence?} Shares measure recovery of the router's gain over
  GPT-2 at comparable target FLOPs (OpenWebText unless stated). Over full runs the tables used more training FLOPs than
  their routers at 124M (0.8--1.7\%) and 350M (3.3--4.3\%). The matched permutation also changes alignment across layers and ran only at 51M and
  124M. Correlations do not establish mediation. The corpus table borrows rarity and depth priors from trained routers.}
  \label{tab:explanations}
  \centering
  \small
  \setlength{\tabcolsep}{4pt}
  \begin{tabular}{@{}>{\raggedright\arraybackslash}p{2.9cm}>{\raggedright\arraybackslash}p{3.3cm}>{\raggedright\arraybackslash}p{4.1cm}>{\raggedright\arraybackslash}p{4.6cm}@{}}
    \toprule
    Explanation & It predicts & Test & Result \\
    \midrule
    Extra parameters alone & A dense model holding the same parameters gains as much & Dense GPT-2 with a 1.5\x\ FFN at
    comparable training FLOPs (\cref{sec:controls}) & Less than half the gain at a tuned rate ($-0.021$ against $-0.060$, 51M); it trails GPT-2 at the default rate \\ \addlinespace[3pt]
    The gate itself & Gating units without skipping any gains as much & GPT-2 FFN with half its units gated, none skipped
    (\cref{sec:controls}) & $-0.007$ \\ \addlinespace[3pt]
    Harder tokens need more width & Width rises with surprisal or entropy & Spearman correlation of the ReLU router's
    width, 124M (\cref{sec:routing}) & $+0.02$ (surprisal), $-0.03$ (entropy); a top-$k$ router that tracks entropy
    ($+0.31$) gains less \\ \addlinespace[3pt]
    Contextual routing is essential for most of the gain & A table keyed by token ID loses most of the gain & Fresh models trained on frozen
    tables (\cref{tab:tables}) & At the default rate, 101\% at 51M, 85\% at 124M and 350M (2 seeds at 350M), 76\% for a 51M MoE; 74\% at a tuned rate (51M, 2 seeds) \\ \addlinespace[3pt]
    Token width alone suffices & Keeping every token's width keeps the gain & Groups redrawn uniformly
    at each token's width, 51M, 3 seeds, default rate (\cref{app:table}) & 68\%, against 101\% for the learned table \\ \addlinespace[3pt]
    Width and group use suffice & Matching both should preserve the gain & Matched permutation with fixed widths.
    Mean absolute changes in group use of 0.14--0.24 percentage points (\cref{tab:matched}) & At the default rate, loss rises in all eight pairs; the matched table keeps 60\% against 85\% for the learned table at 124M (3 seeds)
    and 71\% against 99.6\% at 51M (5 seeds). No penalty detected at a tuned rate (51M, 2 seeds) \\ \addlinespace[3pt]
    Any fixed, diverse assignment & Hashing or shuffling works as well & Hash routing; frequency-matched shuffle
    (\cref{tab:tables}, panel a) & Hashing 20--39\%, shuffle 38--75\% \\ \addlinespace[3pt]
    Grammatical category helps explain the gain & Preserving POS improves on permuted labels & Shuffle that
    keeps each token's majority POS, 51M, 5 seeds (\cref{app:transfer}) & Gain in all five seeds (0.001--0.009 nats).
    Mean 0.006, below our 0.010 threshold \\ \addlinespace[3pt]
    Learned parameter sharing keyed by token ID (favored at the default rate) & The sharing pattern recurs, transfers and can be partly
    built & Seed agreement, transfer and a corpus-statistics table (\cref{sec:transfer}) & Width-adjusted
    agreement across seeds $r = 0.59$ (51M); 100\% from another seed, 94\% and 102\% across corpora; 83\% from corpus
    statistics \\
    \bottomrule
  \end{tabular}
\end{table*}

\textbf{The table at 124M.} We repeat the test at 124M with 3 seeds at 20 tokens per parameter (tok/p), where routing is less predictable
from the token (\cref{tab:predict}). The frozen table trails the router by 0.009
($-0.052 \pm 0.003$ against $-0.062 \pm 0.005$). This gap falls inside our prespecified 0.010 margin by
0.0009, so the table meets our criterion for keeping the gain. It retains 85\%. The shuffled table retains
57\% ($-0.035 \pm 0.007$) and trails the learned table in every seed. Hash routing retains 39\%
($-0.024 \pm 0.005$).

These models share a target budget but differ slightly in realized compute. Each table opens 50\% of groups,
the nominal budget that sets every routed model's training schedule, so a table run spends that budget. The
routers opened fewer than half their groups for most of training. Up to the selected checkpoints, the
tables used 0.76\%, 1.20\% and 1.68\% more training FLOPs than the routers we score them against (seeds
2000, 2001 and 2002), and nearly the same over the full runs.

\textbf{Compute sensitivity.} We have not trained tables at the routers' realized compute. As an estimate,
not a measurement, we charge each model its full run and convert losses with GPT-2's ladder slope, as for
the multipliers in \cref{tab:owt}. The router then saves about 25\% of GPT-2's training FLOPs and the
table 21\%. On the same slope the table's extra FLOPs are worth about 0.003\nats, which would place $D$ at
0.012 (0.009--0.014 by seed), above our 0.010 tolerance. The slope comes from scaling size and data
together, whereas the tables spend their extra FLOPs on wider layers at fixed size and data, so it may
overstate or understate their value. The classification above uses measured losses, as prespecified.

The learned and matched tables used equal FLOPs within each pair, so the matched penalty in
\cref{tab:matched} is a direct comparison at equal compute. The shuffles also match the tables, to
within 0.01\%. The recovery shares are measured against the router and carry the difference above.

The classification depends on one seed (\cref{app:audit}). For each seed we count the first copy to finish all
three runs. We therefore use seed 2000 on L40S GPUs and seeds 2001 and 2002 on A100s, each paired with GPT-2
and the router on the same GPUs. In an A100 copy of seed 2000, which uses the same table, the gap to
the router is 0.020.
Substituting that copy would change the classification to partial recovery. All five runs of that
copy resumed partway, so 5--37\% of training up to the selected checkpoint could have repeated earlier batches
(\cref{tab:resumes}). The copies thus differ in more than GPU type.

The L40S copy of seed 2002 agrees with the A100 copy. On both GPU types, the learned table trails the
router by 0.008\nats\ per token, while hash routing trails the router by 0.037. When trained on seed 2000's table on L40S GPUs, seed 2002 trails its router
by 0.011 and its own table by 0.003, retaining 82\% of the gain compared with 87\%. In both replications,
the gap between the shuffled and learned tables is close to the original gap (0.013 against 0.011 for
seed 2000, and 0.022 against 0.023 for seed 2002).

\textbf{The table at 350M.} At 350M (20 tok/p, seeds 2000 and 2001) we use the same 0.010 thresholds,
set before these runs. The frozen table trails the router by 0.006 in each seed ($-0.035$ against $-0.041$).
It meets our criterion for keeping the gain, retaining 85\%. The shuffled table retains 58\% ($-0.024$)
and trails the learned table by 0.012 and 0.011. The mean penalty across the two seeds exceeds our
threshold by 0.001.

The router opened 47.2\% and 45.4\% of groups on the extraction sample, versus about 50\% for
each table. Over the full runs the routers used 96.8\% and 95.9\% of the training budget.
Both tables and both shuffles used 100.0\%. With the estimate described for 124M, the router saves
about 22\% of GPT-2's training FLOPs and the table 17\%, and the table's extra FLOPs are worth about
0.007\nats, which would place $D$ at 0.013 (0.012 and 0.014 by seed). Charging each model only up to
its selected checkpoint gives savings of 21\% and 14\% and would place $D$ at 0.016.

The selected checkpoints can occur at different steps. For seed 2000 we score the router and
shuffle at step 14,000 and the learned table at step 14,382. By then the table had used
6.24\% more training FLOPs than the scored router and 2.72\% more than the scored shuffle, so the
shuffle penalty for this seed also compares unequal compute.
For seed 2001 all three checkpoints are at step 14,382. The table used 4.28\% more FLOPs
than the router and differed from the shuffle by less than 0.01\%. In every other row of
\cref{tab:tables}, the router, table and controls of a seed were selected at the same step.

The corrected runs and both references used L40S GPUs throughout. For each table and shuffle run we resumed
from the original checkpoint (step 9,500 for seed 2000 and 5,000 for seed 2001), reconstructing each rank's
sampler state to avoid restarting the data stream. Validation loss at the boundary matched to eight decimal
places in all four runs. Both versions trained to 14,382 steps. We scored all four first copies at step 14,000.

The first copies resumed at the same steps on A100 GPUs with their samplers restarted, so 32\% (seed 2000) and 36\% (seed 2001) of their training up to the kept checkpoint (step 14,000) could repeat earlier batches (\cref{tab:resumes}).
Relative to them, the reruns change loss by $-0.0042$ and $-0.0074$ for the table (seeds 2000 and 2001) and by $-0.0017$ and $-0.0074$ for the shuffle.
Recovery rose from 71.06\% to 85.11\% for the learned table and from 47.20\% to 58.13\% for the shuffle.
The mean gap between table and router fell from 0.0120 to 0.0062. The shuffle penalty grew from 0.00988 to
0.01118, changing by $+0.002555$ and $+0.000035$ for seeds 2000 and 2001, respectively. The change in seed
2000 accounts for almost all of the increase. Under a rule fixed before the corrected results, we use the
reruns and retain the first copies for sensitivity analysis. Hardware and the data stream changed together,
and the selected steps differ by up to 382. The loss changes cannot be attributed to replay alone.

\textbf{Tables in other settings.} We repeat the test in four settings at 51M, on FineWeb-Edu, with LLaMA blocks,
at a peak rate of $4.8{\times}10^{-3}$ (2 seeds) and with a six-expert top-4 MoE. In each setting we compare
against GPT-2 and the router trained on the same GPUs (\cref{tab:tables,tab:tables_seeds}). For each token
in each layer, the MoE table stores the four experts the router chose most often. We smooth choice rates
toward the layer mean with four pseudo-counts, so unseen tokens use the layer's most popular experts.
The frozen gates give each chosen expert weight 1/4. MoE hash routing selects four random experts per
token and layer. Because every MoE token uses four experts and the frequency shuffle moves whole rows, the
MoE shuffle permutes intact eight-layer expert sequences among token types: the set of sequences over token types is
unchanged, frequency-weighted expert use moves by 0.21--0.24 percentage points on average, and the mutual
information between adjacent layers' choices changes by less than 1\% in every seed.

The table meets the 0.010 margin on FineWeb-Edu and with LLaMA blocks. At the tuned rate and
for the MoE it misses that margin but meets the prespecified 0.030 threshold for partial recovery. The MoE table trails the scored router by 0.002 in seed 2000 and by 0.020 and 0.022 in seeds 2001 and 2002. Across all four
settings the shuffle trails the learned table by 0.010--0.037 in every seed. The MoE interval for
this penalty still includes zero.

\textbf{A token-only router.} Can a router learn the table directly from the input token? In each layer
we compute the router logits from the token's embedding using LayerNorm, a 64-unit GELU layer and a linear
map to the 4 groups. We train this network from scratch with the rest of the model and count its FLOPs.
It retains 73\% of the gain ($-0.040$ against the router's $-0.054$ on L40S GPUs). This meets our
criterion for partial recovery, though the frozen table from a contextual router retains more.

\input{chapters/tab_tables_seeds}

\section{Transfer, corpus statistics and what routers learn}
\label{app:transfer}

\textbf{Tables from other seeds and corpora.} Seeds 2001 and 2002 trained on seed 2000's 51M table gain
$-0.052 \pm 0.012$, within 0.0022 of their own tables. The assignment thus transfers across runs. It also
transfers across corpora. At 51M, a FineWeb-Edu model trained on an OpenWebText table trails the FineWeb-Edu
router by 0.004, the same gap as with FineWeb-Edu's own table. An OpenWebText model trained on a FineWeb-Edu
table leads the OpenWebText router by 0.001 (3 seeds each). We ran no shuffle or matched permutation in these
transfer settings, so they measure recovery, not the cost of reassignment.

\textbf{A table from a smaller model.} So far, each table has come from a router the same size as the target
model. To test transfer from a smaller model, we map each 30M router's table (6 layers) onto the target layers
by relative depth, preserving the first and last layers. A single threshold sets the fraction of open groups
to the target's 0.5. We pair source seed $s$ with target seed $s$.

At 51M the 30M table incurs a loss penalty of 0.004 relative to the 51M router ($-0.050 \pm 0.006$ against $-0.054 \pm 0.005$),
retaining 92\% of the gain. It meets our prespecified criterion for keeping the gain. The 51M router for
seed 2000 resumed partway, so 15\% of training up to the selected checkpoint could have repeated earlier
batches (\cref{tab:resumes}).

At 124M the transferred table trails the router by 0.015 ($-0.047 \pm 0.004$ against $-0.062 \pm 0.005$),
retaining 76\%. It misses the 0.010 margin but meets the criterion for partial recovery. Its lead over the shuffled 124M table
is 0.012 (0.008, 0.014 and 0.013 by seed), just above the required 0.010. We compare gaps measured on
different GPUs, each relative to a router on the same GPUs as its table. The 124M shuffles ran on L40S
and A100 GPUs. Two copies of one 124M seed differ by 0.008 in such a gap, more than the 0.0016 by which
the lead exceeds 0.010.

We did not test a shuffle of the mapped table or transfer a 51M model's table to 124M. We therefore cannot
separate the 30M grouping from the layer densities carried over by the mapping, or the size difference from
the source model's quality. We ran the 51M transfers on A100s and the 124M transfers on L40S GPUs, each
paired with GPT-2 and the router on the same GPUs. A 30M run uses 34\% of a 51M run's training compute and
6\% of a 124M run's. We use this comparison to study transfer and make no claim of computational savings.

\textbf{A table from corpus statistics.} We build the table in \cref{sec:transfer} on a CPU from
the first 50M OpenWebText training tokens, without running a router or a part-of-speech tagger.
As in class-based language models (\citealp{brown1992class}), the contexts of tokens guide their grouping.

\begin{enumerate}
\setlength{\itemsep}{2.5pt}\setlength{\parskip}{0pt}
\item \emph{Context vectors.} We count left and right neighbors separately, weighting offsets
$\pm 1$ by 1 and $\pm 2$ by 0.5. For positive shifted PMI \citep{levy2014neural} we use shift $k=1$, which reduces to positive PMI.
Row and column sums cover the 4,096 most frequent context types, while the normalization total
counts all contexts. We apply a rank-32 truncated SVD to each matrix and normalize rows of $U\sqrt{\Sigma}$.
\item \emph{Groups.} At relative depth $s$ from 0 to 1, we concatenate the left and right vectors
scaled by $\sqrt{1-s}$ and $\sqrt{s}$, respectively, and normalize. Spherical $k$-means weights
each type by the square root of its count and gives one centroid per group. We standardize cosine
similarities separately for each group, weighting by token frequency.
\item \emph{Scores.} To each similarity we add $-0.45\tanh(z/2)+0.35u$, where $z$ is the
frequency-weighted $z$-score of $\log(1+\mathrm{count})$, and $u$ is $(2s-1)^2$
standardized over layers. One threshold targets a token-weighted open fraction of 0.5.
\end{enumerate}

Both the rarity bonus and the U-shaped depth term reflect patterns in trained routers. We fixed
their coefficients before training without tuning them against a router table. Before training
we measured a co-routing correlation of $r=0.53$ with 51M routers. On the 50M construction tokens,
the fraction of groups open is
0.74, 0.50, 0.40, 0.33, 0.35, 0.42, 0.52 and 0.73 by layer. The router is widest at the
ends and narrowest in layer 2.

\textbf{Corpus controls.} All three seeds share one corpus table. The frequency shuffle moves
entire rows across all layers, just as for the learned tables. Both shuffles preserve unweighted
mask counts in each bin and approximately preserve frequency-weighted layer densities.
The second control replaces the standardized similarities with independent standard normal scores
for each type, layer and group, keeping both priors.

A retrospective check on the same 50M tokens shows that the shuffle and random-score control
change the number of open groups at 53\% and 69\% of positions across layers, respectively.
These comparisons test the full construction. They cannot isolate how much the grouping contributes.

We ran the comparisons on L40S GPUs alongside GPT-2 and the router. The table trails the router
by 0.013, 0.012 and 0.002. The mean of 0.009 is within the prespecified 0.010 margin, although
only one seed is. The random-score table is the better control on average. The corpus table
beats it by 0.018, 0.018 and 0.023, meeting our requirement of at least 0.010 on average and
positive differences in at least two of three seeds.

For the six-expert top-4 MoE, we omit both priors because every token opens four of six experts in every
layer. We measured the table's co-routing correlation with trained MoE routers ($r = 0.43$) before the
runs. The table trails the learned MoE by 0.025, 0.031 and 0.017 (mean 0.024, outside the prespecified
margin of 0.010). Under our rule it keeps part of the gain, retaining 59\% of the learned MoE's gain over
GPT-2 (54\%, 49\% and 72\% by seed). Its frequency-matched shuffle retains 15\%. The table beats this
shuffle by 0.041, 0.013 and 0.023. We required a mean advantage of at least 0.010 and a positive
difference in two of three seeds. The table and shuffle ran together on L40S GPUs. The learned MoE
ran on L40S GPUs on another cluster. The 95\% interval for the shuffle penalty includes zero.

\textbf{Which tokens share units?} We compare independently learned tables on the 4,096 most frequent
OpenWebText tokens (81\% of validation token mass). We sample 1,561 token pairs, drawing both tokens
in each pair from the same frequency bin. For each pair, we measure the fraction of gates across layers
and groups on which the tokens agree. We then correlate these agreement rates across seeds.

The correlation is $r = 0.69 \pm 0.02$ at 51M (8 layers, 20 tok/p). It falls to $0.12$ when we shuffle
one seed's table within frequency bins. With the shuffled correlations in parentheses, the corresponding
values are $0.80 \pm 0.03$ at 124M (12 layers, 30k-step runs at peak rate $3{\times}10^{-4}$, $0.03$),
$0.84 \pm 0.02$ at 350M (24 layers, 20 tok/p, $0.08$) and $0.889 \pm 0.002$ at 774M (36 layers, 20 tok/p,
$0.11$). A stable frequency ordering makes the pairs reproducible across machines.

Deeper models supply more gate bits per pair, which could account for some of the rise with size.
When we use only 8 consecutive layers at a time, $r$ is 0.70--0.80 at 124M,
0.58--0.74 at 350M and 0.54--0.76 at 774M. Agreement also extends beyond spelling. Among lowercase
word pairs alone, $r = 0.60$, $0.70$, $0.78$ and $0.83$.

Two tokens that both open many groups can agree on many gates by chance. In each layer we therefore
subtract the agreement expected if each token independently chose groups at its observed width.
For widths $w_i$ and $w_j$ in groups, $w_i+w_j-2K_{ij}$ of the $G$ gate bits differ
(\cref{app:table}). The fraction that match is $1-(w_i+w_j-2K_{ij})/G$.
Under independent uniform draws each of token $i$'s groups is shared with probability $w_j/G$,
so the expected overlap is $w_iw_j/G$. Subtracting expected from observed agreement gives
$\tfrac{2}{G}(K_{ij}-w_iw_j/G)$. This measure requires no matching of group labels across runs.

\begin{figure*}[tp]
  \centering
  \includegraphics[width=\textwidth]{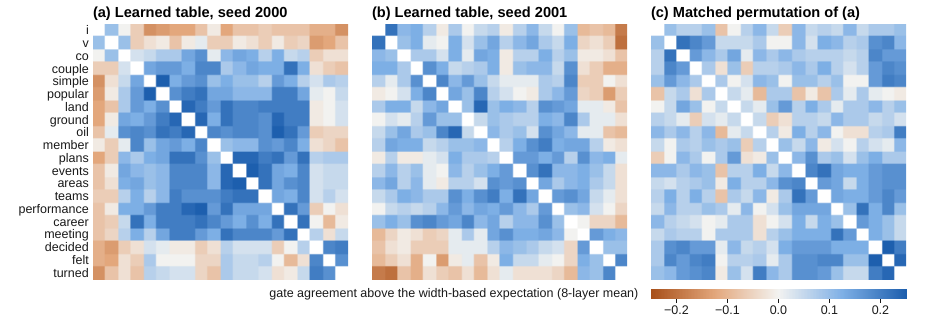}
  \caption{\figtitle{Two 51M routers agree on which token pairs share groups beyond what their widths predict.}
  Each cell gives $\tfrac{2}{G}(K_{ij}-w_i w_j/G)$ averaged over 8 OpenWebText layers ($G=4$).
  We chose the bin holding the 1,000th most frequent type (zero-based ranks 994--1,117) after checking only how many masks move there.
  We show its 20 most frequent word-initial lowercase tokens, ordered by clustering seeds 2002--2004.
  Panels (a) and (b) show default-rate seeds 2000 and 2001. Panel (c) shows seed 2000's matched permutation
  (\cref{fig:thesis}), which changes 74 of these tokens' 160 masks. Mean excess agreement is similar
  (0.08, 0.06, 0.08), but over the 190 pairs the correlation with (b) falls from 0.58 for (a)
  to $-0.07$ for (c).}
  \label{fig:crossseed}
\end{figure*}

At 51M the between-seed correlation in adjusted agreement is 0.594 over three seeds and 0.617 over five
(\cref{fig:crossseed} illustrates one bin). The corresponding values are 0.038 and $-0.002$ for the uniform redraws of \cref{app:table}. Comparing one seed's matched table with the other seeds' learned tables
gives a mean of 0.12. The mean is 0.10 (maximum 0.13) over 199 permutations within cells defined by
layer, frequency bin and width. Restricting the analysis to the 1,409 distinct pairs gives a correlation
of 0.624 (permutation maximum 0.119).

\textbf{Part of speech.} In color-coded samples from Mixtral, expert choice appears to follow syntax more
closely than domain \citep[Fig.~8]{jiang2024mixtral}. \citet{antoine2025pos} report that routing paths
in six MoE models predict part of speech with high accuracy. Here we compare gate agreement between token
types. We fixed the decision rule before tagging. We use spaCy's small English model
\citep{honnibal2020spacy} to tag all 4.43M validation tokens in context. We assign each GPT-2 token the most
common universal POS of the words it starts (median purity 0.96).

Of the 617 lowercase word pairs, 127 share a POS. In every seed these pairs agree on more gates than pairs
with different POS tags. The gaps are 0.100, 0.101, 0.079, 0.070 and 0.047 at 51M, 124M (20 tok/p),
124M (30k steps, $3{\times}10^{-4}$), 350M and 774M, respectively. For each of seven parts of speech,
we also select the three most frequent lowercase words whose majority POS accounts for at least 90\%
of uses among the 4,096 most frequent tokens. Same-POS pairs agree on 0.81 of seed 2001's 32 gates
and different-POS pairs on 0.58.

We permute POS labels 1,000 times within cells defined by frequency bin and spelling class (whitespace, punctuation, number, word continuation, capitalized word or lowercase word). Across settings, the largest
null mean is 0.012 and the largest 99th percentile 0.033 ($p \le 0.001$ at every size). Frequency-shuffled tables
show at most half the observed gap. Among lowercase words, mutual information between POS and routing
pattern is 0.88--1.27 bits per layer, compared with 0.51--0.74 for permuted labels. Randomly generated
tags show no effect ($p$ = 0.05--0.49).

At 51M (layers 3--4, seed 2000) frequent patterns group determiners and demonstratives
(\emph{the, a, that, this}), prepositions and conjunctions (\emph{and, in, for, with}),
auxiliaries and verbs (\emph{is, was, have, said}), pronouns (\emph{it, I, you, they}),
clause punctuation and content nouns (\emph{world, government, game}). We see similar groups
at 124M (layer 4) and 350M (layer 13). This similarity is consistent with the gains from
a different seed's table ($-0.052$) and the smaller gains from a frequency shuffle ($-0.031$).

\textbf{Does part of speech carry part of the gain?} In \cref{sec:matched} we permute token IDs in each
51M table within cells defined by frequency bin and majority POS. The tags come from the validation text on which we score, one label per token type; the primary matched comparison uses no tags. For the control, we first permute POS
labels among types whose label occurs at least twice in the bin, preserving cell sizes.
We sort token types by decreasing frequency and start counting ranks at zero. A bin starting at rank
$s$ contains the next $\max(16,\lfloor s/4\rfloor)$ types, or all remaining types if fewer are left.
Both POS conditions move every type sharing its cell with another, leaving the same 7.9\% of
token mass in place. They use 100.0--100.2\% of the training budget. Layer densities change by up
to 0.045 for the POS table and 0.016 for the control. The separate frequency shuffle uses
narrower bins of $\max(4,\lfloor s/8\rfloor)$ types.

As prespecified, we count every seed that finished before our analysis cut-off; all five did. The POS table gains $-0.040 \pm 0.005$ over five
seeds and the control $-0.034 \pm 0.006$. The difference is positive in every seed (0.001 to 0.009)
but falls below the required 0.010. We therefore make no causal claim for POS. The mean difference
was 0.007 over the first three seeds and is 0.006 over five (\cref{sec:matched}). The frequency
shuffle uses different bins and permutes tokens at random. Over five seeds, the POS table recovers
37\% of that shuffle's 0.022 loss relative to the learned table. The control recovers 10\%.

\textbf{What the routers' grouping tracks.} For 1,428 of the 1,561 pairs above, both tokens occur at least
five times in the validation windows we use to average FFN outputs. For these pairs, we measure context
similarity by the cosine between positive-PMI SVD vectors built from $\pm 2$-token contexts at rank 32 on the first
50M training tokens. Context similarity correlates with the similarity of the tokens' mean FFN outputs in
a dense GPT-2 ($r = 0.71$--$0.75$ at 51M, 124M and 350M, one model each).

FFN similarity in turn correlates with how often trained ReLU routers assign the same gates to the two
tokens, averaged over three seeds ($r = 0.66$--$0.69$, compared with 0.06--0.10 for a frequency-shuffled
table). After controlling for the third measure in each comparison, the correlations remain at
$r = 0.45$--$0.62$. At 51M both associations hold within frequency bins (0.74 and 0.68) against a
permutation null of 0.02--0.04. Context similarity also correlates directly with co-routing
($r = 0.50$--$0.55$).

The same dense model's learned input embeddings are tied to its output layer. Embedding similarity
correlates less strongly with co-routing ($r = 0.25$--$0.43$). Frequency accounts for the spread,
with correlations of 0.36--0.39 within bins. At 51M the correlation is lower than for any individual
FFN layer (0.43 against 0.54--0.63). These correlations do not establish mediation. We did not train
a router on embedding clusters.

\textbf{Predicting routing from the token.}\label{app:predict} For each routed unit (a ReLU extension group,
the top-$k$ routed bit or an expert), we tabulate how often each input token opens it. We use the
even-numbered windows among 1,000 evenly spaced validation windows of 1,024 tokens to build the table
and the odd-numbered windows to evaluate it. One pseudo-count shrinks each token's rate toward the
unit's overall rate. A second table uses the previous and current tokens and falls back to the first
table for unseen pairs.

The routers are about equally predictable (\cref{tab:predict}). At 51M and 124M, the input token alone
gives an AUC of 0.90--0.94 per unit. When a prefetcher fetches as many units as are open on average,
it catches 85--91\% of the open units. This share reaches 97--100\% when it fetches 1.5\x\ as many.
The previous token adds about 0.02 AUC. The token almost determines routing in layer 1 (AUC 0.99 at 51M).
The last layers are the least predictable (0.88). Predictability falls with size, from AUC 0.95 at 30M
to 0.89 at 350M. With one decision per 16 tokens (the chunked 4\x\ pool of \cref{app:law}), AUC falls
to 0.60. A token-based prefetcher could thus load routed weights before a layer runs, as pre-gated MoE
does for experts \citep{hwang2023pregated}. Per-token width offers no clear advantage here over top-$k$
routing or MoE.

\begin{table}[tp]
  \caption{\figtitle{Token identity predicts much of the routing on held-out OpenWebText windows.}
  We fit lookup tables on separate windows and average over layers and 3 seeds. Open is the share of
  active routed units. AUC measures prediction per unit from the current token alone or with the previous
  token. Caught measures the fraction of active units a prefetcher finds at 1\x\ or 1.5\x\ the mean active
  count. Random selection gives the open share times that factor. MoE-2 uses one of 2 experts, MoE-6
  uses four of 6, and the ReMoE variant has no base. $^\ast$The 30k-step runs of \cref{fig:routing}.
  Others use 20 tokens per parameter. $^1$Excludes one seed's first layer, which routes all tokens
  to the same expert.}
  \label{tab:predict}
  \centering
  \small
  \setlength{\tabcolsep}{3pt}
  \begin{tabular}{@{}llccccc@{}}
    \toprule
    & & & \multicolumn{2}{c}{AUC} & \multicolumn{2}{c}{Caught} \\
    \cmidrule(lr){4-5} \cmidrule(l){6-7}
    Size & Router & Open & Token & + prev. & 1\x & 1.5\x \\
    \midrule
    124M$^\ast$ & ReLU & 0.50 & 0.90 & 0.92 & 0.85 & 0.97 \\
     & top-$k$ & 0.50 & 0.94 & 0.95 & 0.87 & 0.98 \\
     & MoE-2 & 0.50 & 0.94$^1$ & 0.95$^1$ & 0.87 & 0.98 \\
    \midrule
    51M & ReLU & 0.51 & 0.94 & 0.95 & 0.87 & 0.97 \\
     & no base & 0.65 & 0.93 & 0.94 & 0.91 & 0.99 \\
     & MoE-6 & 0.67 & 0.94 & 0.95 & 0.91 & 1.00 \\
    \midrule
    30M & ReLU & 0.51 & 0.95 & 0.96 & 0.89 & 0.98 \\
    124M & ReLU & 0.50 & 0.91 & 0.93 & 0.85 & 0.97 \\
    350M & ReLU & 0.46 & 0.89 & 0.90 & 0.81 & 0.95 \\
    \bottomrule
  \end{tabular}
\end{table}

\begin{figure}[tbp]
  \centering
  \includegraphics[width=\columnwidth]{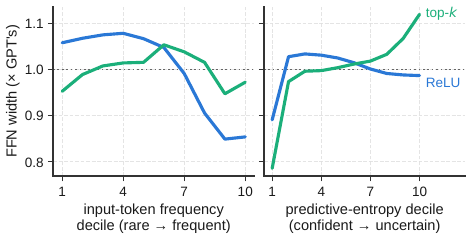}
  \caption{\figtitle{ReLU assigns more width to rare tokens and top-$k$ to uncertain positions.}
  Mean width relative to GPT by decile of frequency (left) and predictive entropy (right).
  We pool 12 layers and average 3 seeds at 124M on OpenWebText (30k steps, peak rate
  $6{\times}10^{-4}$). ReLU width (blue) falls with frequency and varies little with entropy.
  Top-$k$ width (green) rises with entropy. Surprisal behaves similarly. On WikiText-103,
  ReLU width also falls with frequency (Spearman $-0.39$) and top-$k$ width rises with entropy ($+0.21$).}
  \label{fig:routing}
\end{figure}

\textbf{Routing across layers.} ReLU routing gives layers very different widths. On OpenWebText (the 124M
models of \cref{fig:routing}), the router uses 11\% of the extension in layer 2 and 75\% in layer 12.
The router uses most of the extension in the first and last layers.
On WikiText-103 we vary the share of tokens routed to the extension at each
layer, holding the mean at 0.5. With top-$k$ routing, validation loss is
3.131 for a flat profile, 3.126 for a narrow middle or the ReLU router's
profile, 3.136 for a wide middle and 3.137 for the reversed ReLU profile.
Using the ReLU profile closes about a fifth of the gap to ReLU routing (3.103).

\subsection{How much a trained router relies on context}
\label{app:context}

The frozen tables test what a fresh model can learn when the token fixes its gates. To measure how much a
trained router relies on context, we exchange gate vectors between occurrences of the same token in different
contexts. We use OpenWebText ReLU routers trained at 20 tokens per parameter (51M with 5 seeds and 124M
with 3 seeds). We designed this exploratory analysis after seeing the frozen-table results. We did not
use its results to select any model, table or checkpoint.

\textbf{Sample and intervention.} We select validation tokens consisting of a space
followed by at least three lowercase letters. Each of the noun and verb tags must occur at least
20 times and account for at least 20\% of the two tags combined. For each type we sample
64-token prefixes ending at that token from different documents. We use spaCy to tag the final
24 tokens of each prefix, withholding the continuation.

We retain types with at least eight sampled occurrences of each tag. We take equal, even counts
of up to 32 per tag. Each quadruple contains two noun and two verb tags for the same token ID
in four documents. Documents can recur across types. This gives 4,414 quadruples and 360 types.

At the final position, we replace the pre-ReLU gate vectors in all layers with those of another occurrence
of the same token. We exchange gates within roles or across roles, averaging over both pairings for
the cross-role exchange. We keep the prefix and weights fixed, recompute later layers and score the
next token. Within a quadruple the exchange preserves each layer's distribution of gate vectors.
It can change the width, group membership and gate strengths of an individual occurrence.

We first average over occurrences of each token type, then give equal weight to types and seeds.
We report 95\% percentile intervals from 5,000 bootstrap resamples of token types, conditional on
these models and contexts.

\textbf{Results.} Swapping gates between occurrences with the same tag raises next-token loss by
0.232 [0.218, 0.248] nats at 51M and 0.367 [0.345, 0.389] at 124M. Swapping across tags costs
a further 0.828 [0.781, 0.873] and 1.024 [0.967, 1.082]. These additional costs are 0.856,
0.984, 0.751, 0.932 and 0.615 for 51M seeds 2000--2004, and 1.165, 0.916 and 0.991 for
124M seeds 2000--2002.

In all eight models the additional cost is larger when we swap only in the upper half of the
layers than when we swap only in the lower half (0.585 against 0.098 at 51M, 0.534 against
0.180 at 124M). The effects across layers need not add.

In a separate test we replace gates in every layer with the learned binary mask times the
token's mean gate weight conditional on opening during extraction. If we never see that gate
open for the type, we use the group's mean positive weight in that layer. This replacement
changes both membership and strength. It costs 0.351 [0.332, 0.371] and 0.420 [0.397, 0.443],
more than a same-tag swap.

\textbf{Word boundaries.} A prefix can end inside a word. In a retrospective check we excluded
quadruples where an alphabetic character followed any sampled token. This left 3,843 quadruples
and 340 types. The additional costs of exchanging across tags were 0.876 and 1.090. We used the full text to
screen types and check boundaries. Individual labels and gates used only the prefix.

A trained model is sensitive to which occurrence supplies its gates, even within a tag.
Contexts can differ in many ways and the tags can be wrong. The exchange cannot isolate the
effect of grammatical role. A fresh model has time to adapt to fixed gates from the outset.

\subsection{Combining fixed and contextual routing}
\label{app:hybrid}

\textbf{Designs.} We specified four comparisons before starting this exploratory 51M study
(\cref{tab:hybrid}). All models train from scratch.
\begin{itemize}
\setlength{\itemsep}{2.5pt}\setlength{\parskip}{0pt}
\item We fix either the lower or the upper four layers to the same seed's final table.
The remaining layers route by context.
\item We fix all layers using a table extracted after 10\% of router training or at the end.
\item We add corpus scores to contextual routing in every layer. For hidden state $x$ and
token type $t$, group $g$ in layer $\ell$ receives gate
$\mathrm{ReLU}(w_{\ell g}^{\top}x+\alpha_\ell s_{\ell g}(t))$.
\end{itemize}

For $s$ we subtract the threshold from each corpus score (including the router-derived rarity
and depth terms of \cref{app:transfer}) and divide by the standard deviation of all scores.
We set the single resulting zero to $10^{-6}$ so the initial open groups match the binary table.
The weights $w$ start at zero and the learned scale $\alpha_\ell$ at one. The control permutes
score vectors within frequency bins, using one permutation per seed across all layers.

All runs of a seed see the same batches in the same order, finish without a restart and use one GPU type, which differs
between seeds (L40S, A100 and H100 for seeds 2000, 2001 and 2002). They use 98.3--100.0\% of GPT-2's training FLOPs. The study has its own data order and
includes no GPT-2 run, so we compare losses within a seed and do not convert them into shares of the gain.

\textbf{Adding corpus scores.} Corpus scores lower loss relative to shuffled scores by 0.023, 0.017 and 0.015
(mean 0.018). Our rule requires at least 0.010 on average and a consistent sign across all seeds, and both hold. The two models
share the same initialization and score distribution, with a separate learned scale in each layer.

The corpus scores also lower loss relative to the plain router, by 0.014, 0.014 and 0.017. Initialization
alone does not explain the improvement: the shuffled model shares that initialization yet changes loss
relative to the plain router by $+0.009$, $+0.002$ and $-0.001$. After training, $\alpha_\ell$ is 0.75--0.91 for the corpus scores and
0.44--0.80 for the shuffled scores. Both models open 47--49\% of the gates compared with the plain
router's 50--51\% and use 0.5--1.1\% fewer training FLOPs. As in the frequency shuffle of
\cref{app:table}, permuting the scores can change a token's width, so the comparison does not separate
width from grouping.

\textbf{Which layers to fix.} Fixing the lower four layers reduces loss relative to fixing the upper four
in all three seeds, by 0.0073, 0.0099 and 0.0121 (mean 0.0097). We set no threshold for this comparison. The mean falls just below the 0.010
threshold we use elsewhere, so we treat this result as suggestive. It agrees with the gate exchanges
in \cref{app:context}, where exchanging gates in the upper half costs more. Fixing the lower layers
also lowers loss relative to the plain router by 0.004, 0.007 and 0.001. Fixing the upper layers raises it by
0.004, 0.003 and 0.011. The fixed half comes from a fully trained router, so this design needs a second training run.

\textbf{How early a table can be read.} The table extracted after 10\% of training agrees with the final
table on 82--84\% of gates, weighted by token frequency. The early
table trails the final table in all three seeds, by 0.007, 0.003 and 0.008 (mean 0.006), within our 0.010 margin.
Relative to the plain router, the final table changes loss by $-0.001$, $0.000$ and $+0.003$.

\begin{table}[tp]
  \caption{\figtitle{Corpus scores lower validation loss relative to shuffled scores in all three seeds.}
  OpenWebText 51M, nats per token, one run per cell. Fixed layers use the same seed's table.
  The other layers route by context. We pair the planned comparisons by seed and compute differences
  before rounding. A positive value favors the second design.}
  \label{tab:hybrid}
  \centering
  \small
  \setlength{\tabcolsep}{2pt}
  \begin{tabular}{@{}lcccc@{}}
    \toprule
    & \multicolumn{3}{c}{Seed} & \\
    \cmidrule(lr){2-4}
    Design & 2000 & 2001 & 2002 & Mean \\
    \midrule
    Plain router & 3.752 & 3.752 & 3.750 & \\
    Lower 4 layers fixed & 3.748 & 3.745 & 3.750 & \\
    Upper 4 layers fixed & 3.755 & 3.755 & 3.762 & \\
    All fixed, final table & 3.750 & 3.752 & 3.754 & \\
    All fixed, 10\% table & 3.757 & 3.755 & 3.761 & \\
    Corpus scores added & 3.738 & 3.738 & 3.734 & \\
    Shuffled scores added & 3.761 & 3.754 & 3.749 & \\
    \midrule
    \multicolumn{5}{@{}l}{\emph{Differences}} \\
    Shuffled $-$ corpus & $+0.023$ & $+0.017$ & $+0.015$ & $+0.018$ \\
    Plain $-$ corpus & $+0.014$ & $+0.014$ & $+0.017$ & $+0.015$ \\
    Upper $-$ lower fixed & $+0.007$ & $+0.010$ & $+0.012$ & $+0.0097$ \\
    10\% $-$ final table & $+0.007$ & $+0.003$ & $+0.008$ & $+0.006$ \\
    \bottomrule
  \end{tabular}
\end{table}

\section{Scaling, baselines and robustness}
\label{app:owt}

\Cref{tab:shared,tab:owt51} list the 51M designs of \cref{fig:worth}, and \cref{tab:owt124} the 124M
ones.

\subsection{Designs at 51M and 124M}

\begin{figure}[!htbp]
  \centering
  \includegraphics[width=\columnwidth]{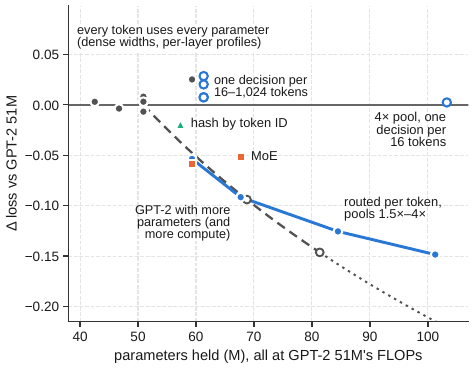}
  \caption{\figtitle{Up to a 2\x\ FFN pool, routed models approach the loss
  of dense models with as many parameters.} OpenWebText 51M at 20 tokens per parameter.
  Each point gives $\Delta$ from GPT-2 51M at its target budget (3 seeds).
  The dashed curve shows larger GPT-2 models trained on the same tokens with proportionally
  more compute (one seed per size, dotted past 81M). It estimates what
  the parameters would be worth if every token used them. Gray points show dense
  and per-layer designs. Blue points show per-token width with pools of 1.5\x\ to 4\x\
  GPT-2's FFN units. Hollow blue points show one routing decision per 16 to 1,024 tokens.
  We shift them 2M right and the hash point 2M left for visibility. The rightmost point uses the 4\x\ pool.
  Orange shows MoE and green shows hash routing by token ID.}
  \label{fig:worth}
\end{figure}

\textbf{Effective parameter count.}\label{sec:expansion}
We estimate how large a dense GPT-2 would need to be to reach each model's loss
on the same tokens, following \citet{clark2022unified}. We use the loss curve for GPT-2
from 30M to 81M parameters (\cref{fig:worth}). The 1.5\x\ and 2\x\ routed pools
hold 59M and 68M parameters. They match the losses of dense models with
about 60M and 68M parameters, respectively.

The 3\x\ and 4\x\ pools lower loss further ($-0.125$ and $-0.148$ relative to GPT-2 51M).
Their effective increases in size amount to 75\% and 62\% of the extra parameters.
Similar diminishing returns appear in MoE scaling studies
\citep{clark2022unified} and on WikiText-103
(\cref{app:wikitext}). Loss rises for a dense 1.5\x\ FFN trained on fewer tokens
($+0.025$) and for the default pool with shared routing decisions ($+0.007$ to $+0.028$).

\begin{table}[tp]
  \caption{\figtitle{The best shared width profiles improve on GPT-2 by 0.004\nats.}
  OpenWebText validation loss differences from GPT-2 51M (3.809, 20 tokens per parameter),
  paired over 3 seeds ($\pm$1 SD) at its target training budget. The parameter column counts stored weights.
  We test rising (OpenELM-style) and falling widths, as well as the router's layer
  profile fixed in a dense model. \Cref{tab:tuned} repeats four designs at a tuned learning rate.
  U-shaped: 1.5\x\ the FFN in the first and last layers, falling linearly to 0.5\x\ in the middle two.
  $^\dagger$On A100 GPUs, paired with GPT-2 on the same GPUs.}
  \label{tab:shared}
  \centering
  \small
  \setlength{\tabcolsep}{4pt}
  \begin{tabular}{@{}lcc@{}}
    \toprule
    Width shared by all tokens & Params & $\Delta$ vs GPT-2 \\
    \midrule
    FFN rising with depth & 51M & $-0.004 \pm 0.001$ \\
    FFN falling with depth & 51M & $+0.008 \pm 0.006$ \\
    U-shaped FFN$^\dagger$ & 51M & $+0.009 \pm 0.006$ \\
    Routing's profile, fixed & 51M & $+0.003 \pm 0.002$ \\
    Uniform FFN, 0.5\x & 43M & $+0.003 \pm 0.006$ \\
    Uniform FFN, 0.75\x & 47M & $-0.004 \pm 0.007$ \\
    Uniform FFN, 1.5\x & 59M & $+0.025 \pm 0.013$ \\
    \midrule
    Per-token width (\cref{sec:results}) & 59M & $\mathbf{-0.054 \pm 0.006}$ \\
    \bottomrule
  \end{tabular}
\end{table}

\begin{table}[tp]
  \caption{\figtitle{At a tuned learning rate, the falling profile ties GPT-2, the rising one trails it, and shared
  parameters gain less than half as much as routed ones.} OpenWebText 51M at peak learning rate $4.8{\times}10^{-3}$
  (where GPT-2 51M stops improving; \cref{tab:lr}), not tuned per design; full-validation loss difference from GPT-2 51M at that rate
  (3.485), paired by seed, $\pm$1 SD, all at GPT-2's training FLOPs, on L40S GPUs; 2 seeds (3 for GPT-2, the rising profile and the 1.5\x\ FFN). Per-token width gains $-0.058$ on A100s (\cref{tab:lr}, 2 GPT-2 seeds) and $-0.059$ with both models rerun on another cluster's L40S GPUs (the references of \cref{tab:tables}).}
  \label{tab:tuned}
  \centering
  \small
  \setlength{\tabcolsep}{4pt}
  \begin{tabular}{@{}lcc@{}}
    \toprule
    Design & Params & $\Delta$ vs GPT-2 \\
    \midrule
    FFN rising with depth & 51M & $+0.032 \pm 0.010$ \\
    FFN falling with depth & 51M & $-0.006 \pm 0.013$ \\
    Uniform FFN, 1.5\x & 59M & $-0.021 \pm 0.009$ \\
    \midrule
    \textbf{Per-token width} & 59M & $\mathbf{-0.060 \pm 0.016}$ \\
    \quad one decision / 16 tokens & 59M & $-0.019 \pm 0.004$ \\
    \bottomrule
  \end{tabular}
\end{table}

\begin{table}[tp]
  \caption{\figtitle{Increasing the routed pool lowers loss. Sharing decisions across
  a chunk removes the gain at 51M at the default rate.} OpenWebText validation loss difference from GPT-2
  (3.809, 20 tokens per parameter), paired by seed ($\pm$1 SD), 3 seeds
  (2 for another seed's table) at GPT-2's target training budget.
  $^*$Same FFN projection parameter count as per-token width. MoE also matches
  the target projection FLOPs per token. The wider GPT-2 trains for fewer steps.
  The gated FFN skips nothing. Fixed gates come from a hash or
  the per-token width run's routing as a table, with token IDs shuffled among tokens of similar frequency or as learned
  (\cref{app:table}). With one decision per 256 or 1,024 tokens the router opens fewer groups and spends 92--98\% of
  the budget. Pooled router: each chunk takes the gates of the mean router logits over the 16 tokens ending
  at its first token. $^\dagger$On A100 GPUs, paired with GPT-2 on the same GPUs.}
  \label{tab:owt51}
  \centering
  \small
  \setlength{\tabcolsep}{3.5pt}
  \begin{tabular}{@{}lcc@{}}
    \toprule
    Design & Params & $\Delta$ vs GPT-2 \\
    \midrule
    Per-token width (ReLU) & 59M & $-0.054 \pm 0.006$ \\
    \quad one decision / 16 tokens & 59M & $+0.007 \pm 0.005$ \\
    \quad 16 tokens, pooled router$^\dagger$ & 59M & $+0.009 \pm 0.012$ \\
    \quad one decision / 64 tokens & 59M & $+0.007 \pm 0.005$ \\
    \quad one decision / 256 tokens & 59M & $+0.020 \pm 0.010$ \\
    \quad one decision / 1{,}024 tokens & 59M & $+0.028 \pm 0.010$ \\
    \quad pool of 2\x\ the FFN & 68M & $-0.092 \pm 0.004$ \\
    \quad pool of 3\x & 85M & $-0.125 \pm 0.004$ \\
    \quad pool of 4\x & 101M & $-0.148 \pm 0.001$ \\
    \quad 4\x, one decision / 16 tokens & 101M & $+0.002 \pm 0.002$ \\
    No base slice (ReMoE) & 59M & $-0.066 \pm 0.005$ \\
    MoE, 6 experts, top-4$^*$ & 59M & $-0.059 \pm 0.004$ \\
    MoE, 2 experts, top-1 & 68M & $-0.052 \pm 0.006$ \\
    \textit{Routing fixed by token ID:} & & \\
    \quad hash of the token & 59M & $-0.019 \pm 0.008$ \\
    \quad learned table, shuffled & 59M & $-0.031 \pm 0.012$ \\
    \quad learned table & 59M & $-0.054 \pm 0.007$ \\
    \quad table from another seed & 59M & $-0.052 \pm 0.012$ \\
    GPT-2, 1.5\x\ FFN$^*$ & 59M & $+0.025 \pm 0.013$ \\
    Gated GPT-2 FFN & 51M & $-0.007 \pm 0.005$ \\
    \bottomrule
  \end{tabular}
\end{table}

\begin{table}[tp]
  \caption{\figtitle{At 124M, sharing a routing decision across 16 tokens
  also removes the gain.} Validation loss difference from GPT-2 124M
  (3.421, 20 tokens per parameter), paired over 3 seeds ($\pm$1 SD) at its
  target training budget. The six-expert MoE matches the FFN projection parameters
  and target projection FLOPs of per-token width.
  U-shaped: as in \cref{tab:shared}, over 12 layers. $^\dagger$On A100 GPUs, paired with GPT-2 on the same GPUs.}
  \label{tab:owt124}
  \centering
  \small
  \setlength{\tabcolsep}{3.5pt}
  \begin{tabular}{@{}lcc@{}}
    \toprule
    Design & Params & $\Delta$ vs GPT-2 \\
    \midrule
    Per-token width (ReLU) & 152M & $-0.062 \pm 0.005$ \\
    \quad one decision / 16 tokens & 152M & $+0.011 \pm 0.011$ \\
    \quad pool of 4\x\ the FFN & 294M & $-0.150 \pm 0.005$ \\
    \quad 4\x, one decision / 16 tokens & 294M & $-0.003 \pm 0.006$ \\
    GPT-2, 1.5\x\ FFN, fewer steps & 152M & $+0.027 \pm 0.007$ \\
    FFN rising with depth & 124M & $+0.002 \pm 0.004$ \\
    FFN falling with depth & 124M & $+0.011 \pm 0.002$ \\
    U-shaped FFN$^\dagger$ & 124M & $+0.014 \pm 0.005$ \\
    MoE, 2 experts, top-1 & 180M & $-0.048 \pm 0.006$ \\
    MoE, 6 experts, top-4 & 152M & $-0.042 \pm 0.007$ \\
    \bottomrule
  \end{tabular}
\end{table}

\textbf{Width across layers.} In the 51M and 124M layer profiles we varied only FFN width. We tested a tuned rate only at 51M
(\cref{tab:tuned}) and did not tune it separately for each profile. Tapered language models favor a profile
that narrows with depth at 440M--1.3B \citep{bayat2026tapered}. At our default rate, this profile trailed GPT-2 in
every seed at 51M and 124M. At the tuned rate, it tied GPT-2 and the rising profile trailed by 0.032\nats.
A U-shaped profile with wider first and last layers also trailed GPT-2 at both sizes
(\cref{tab:shared,tab:owt124}). We did not test profiles that also vary the width of attention and the active slice of the residual stream \citep{wu2026variablewidth}.

\textbf{Shakespeare-char.} Per-token width trails GPT on Shakespeare-char, where GPT overfits (about 160 epochs), by
0.029, while it leads on WikiText-103 ($-0.050$) and OpenWebText 51M ($-0.054$).

\subsection{The compute-optimal ladder}

\begin{figure}[tbp]
  \centering
  \includegraphics[width=\columnwidth]{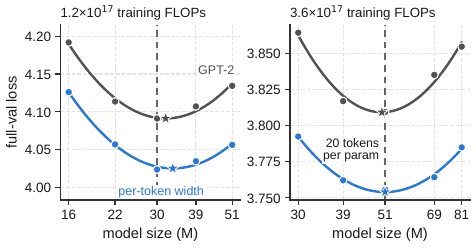}
  \caption{\figtitle{Both models perform close to their fitted minima at 20 tokens per parameter.}
  OpenWebText full validation loss against model size at the 30M
  and 51M ladder budgets ($1.24{\times}10^{17}$ and $3.62{\times}10^{17}$ training FLOPs), five sizes each at peak
  learning rate $3{\times}10^{-4}$: one seed per size, except at 20 tokens per parameter (dashed line), where the
  points are the ladder's 3-seed means. Curves: quadratic fits in log size; stars: each fit's best size. The ladder's
  points sit within 0.002\nats\ of each fitted minimum, and per-token width is below GPT-2 at every size.}
  \label{fig:isoflop}
\end{figure}

\begin{figure}[tbp]
  \centering
  \includegraphics[width=\columnwidth]{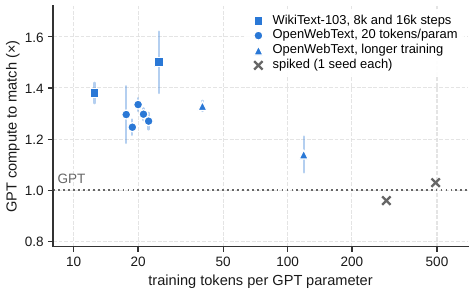}
  \caption{\figtitle{The compute advantage holds from 12 to 119 tokens per parameter.} The compute GPT needs to match
  per-token width, against training tokens per GPT parameter (log scale): WikiText-103 at 8k and 16k steps,
  OpenWebText 30M--774M at 20 tokens per parameter, and OpenWebText trained longer (51M on 2\x\ the tokens, 124M for
  30k steps). Points and bars give the mean and $\pm$1 SD of per-seed multipliers (3 seeds);
  we spread the 20-token points horizontally for visibility. Gray crosses: two single-seed 30k-step
  runs (30M, 51M) whose training spiked. Not shown: two estimates past GPT's largest budget, WikiText-103 at 32k
  steps (${\geq}1.93$\x) and OpenWebText 51M at 4\x\ the tokens (${\approx}1.48$\x; \cref{tab:owt}).}
  \label{fig:regime}
\end{figure}

\Cref{tab:owt} reports the ladder of \cref{fig:owt_ladder} with each size's multiplier and perplexity, plus 51M
trained on 2\x\ and 4\x\ the tokens and 124M trained 30k steps; in perplexity, per-token width sits 3.3--6.5\% below
GPT-2 at every size. \Cref{fig:isoflop} checks the choice of 20 tokens per parameter at the two smallest budgets, and
\cref{fig:regime} gives the multiplier from 12 to 119 tokens per parameter. Two further single-seed runs far past
compute-optimal, 30M and 51M trained 30k steps (about 493 and 290 tokens per parameter), both had loss spikes and reached
multipliers of only 1.03\x\ and 0.96\x.

In the ladder every seed of per-token width beats the matching GPT-2 seed, and
the power-law fits are $L \propto C^{-0.0654}$ (GPT-2) and $C^{-0.0655}$ (per-token width). At nanoGPT's peak learning
rate $6{\times}10^{-4}$ (124M, 30k steps), GPT-2 diverged in seeds 2001 and 2002 (from steps 15.2k and 18.3k) and the
two-expert MoE in all three, while per-token width with ReLU or top-$k$ routing stayed stable in all six runs. In the same
30k-step comparison at $3{\times}10^{-4}$, every 124M run's largest pre-clipping gradient norm after step 100 stays below 10
(GPT-2 3.1--3.5, MoE 2.5--2.9, per-token width 2.7--8.2).

One GPT-2 run at 51M and 80 tokens per parameter (seed 2000) became unstable near the end of training. Logged gradient
norms first exceeded 10 at step 19,920 of 20,724, and validation loss ended 0.08 above its best periodic estimate. We
score the checkpoint selected at step 18,000, before the instability, and report all three seeds. Without this seed the
mean difference in \cref{tab:owt} would be $-0.071$ instead of $-0.069$.

\begin{table*}[tp]
  \caption{\figtitle{On OpenWebText per-token width beats GPT-2 in every compute-optimal seed, and with 2--6\x\ the
  tokens.} Full-validation loss and perplexity ($e^{\text{loss}}$, the geometric mean over seeds); 3 seeds,
  $\Delta$ paired by seed. ``Tok/p'': training tokens per GPT parameter. Peak learning rate
  $3{\times}10^{-4}$ (774M: $2.5{\times}10^{-4}$; other rates: \cref{tab:lr}; FineWeb-Edu and LLaMA blocks: \cref{tab:robust}). Multipliers use
  GPT-2's fitted ladder slope (\cref{sec:setup}) and realized compute; $^\S$against GPT-2 51M's own curve at 20, 40 and
  80 tok/p; $^\dagger$against GPT-2s of 30M--124M trained on the same 14.7B tokens, extrapolated
  past 124M. With each model at its own best rate (\cref{tab:lr}) and GPT-2's slope refitted at its best rates
  ($C^{-0.057}$), the multipliers are 1.16\x\ (30M), 1.35\x\ (51M) and 1.44\x\ (124M and 350M). One GPT-2 run at
  80 tok/p became unstable after its selected checkpoint (see text). $^*$Seed 2002: A100s, H200s.}
  \label{tab:owt}
  \centering
  \small
  \begin{tabular}{@{}lccccccc@{}}
    \toprule
    & & \multicolumn{3}{c}{Loss} & \multicolumn{2}{c}{Perplexity} & \\
    \cmidrule(lr){3-5} \cmidrule(lr){6-7}
    Size, setting & Tok/p & GPT-2 & Per-token & $\Delta$ & GPT-2 & Per-token & Mult. \\
    \midrule
    30M & 20 & 4.091 & 4.024 & $-0.068 \pm 0.023$ & 59.8 & 55.9 & 1.29\x \\
    51M & 20 & 3.809 & 3.756 & $-0.054 \pm 0.006$ & 45.1 & 42.8 & 1.25\x \\
    124M & 20 & 3.421 & 3.359 & $-0.062 \pm 0.005$ & 30.6 & 28.8 & 1.33\x \\
    350M & 20 & 2.932 & 2.890 & $-0.042 \pm 0.004$ & 18.8 & 18.0 & 1.30\x \\
    774M$^*$ & 20 & 2.694 & 2.660 & $-0.034 \pm 0.004$ & 14.8 & 14.3 & 1.27\x \\
    51M & 40 & 3.594 & 3.543 & $-0.051 \pm 0.004$ & 36.4 & 34.6 & 1.33\x$^\S$ \\
    51M & 80 & 3.468 & 3.399 & $-0.069 \pm 0.018$ & 32.1 & 29.9 & ${\approx}1.48$\x$^\S$ \\
    124M, 30k steps & 119 & 3.052 & 3.010 & $-0.042 \pm 0.019$ & 21.1 & 20.3 & 1.14\x$^\dagger$ \\
    \bottomrule
  \end{tabular}
\end{table*}

\Cref{tab:downstream_ladder} gives zero-shot accuracy on the compute-optimal ladder.

\begin{table*}[tp]
  \caption{\figtitle{The contextual router gains 1.0--1.2 points over GPT-2
  on four zero-shot tasks at 350M and 774M.} On three further tasks it gains
  about 0.5 points or less.
  OpenWebText, 20 tokens per GPT parameter, comparable training FLOPs, 3 seeds;
  accuracy in \% (acc\_norm for HellaSwag and ARC-Challenge, acc otherwise), scored in float32 with
  lm-evaluation-harness prompts and metrics
  \citep{gao2023lmeval,zellers2019hellaswag,paperno2016lambada,bisk2020piqa,clark2018arc,sakaguchi2021winogrande,welbl2017sciq};
  our evaluator matches lm-evaluation-harness scores for OpenAI's GPT-2 124M to four decimals. $\Delta$: the
  task average, paired by seed against GPT-2 of the same size ($\pm$1 SD). Chance is 25\% on HellaSwag
  and ARC-Easy and 50\% on PIQA, and one run's standard error is about 0.5--1 point per
  task. On three more harness tasks (ARC-Challenge, WinoGrande and SciQ), per-token
  width changes the average by $+0.09 \pm 0.44$, $+0.18 \pm 0.80$, $+0.52 \pm 0.11$ and $+0.20 \pm 0.84$ points at 51M,
  124M, 350M and 774M (GPT-2: 41.73, 44.60, 48.88 and 51.41), and ARC-Challenge and WinoGrande stay near chance (25\%
  and 50\%) at every size.}
  \label{tab:downstream_ladder}
  \centering
  \small
  \begin{tabular}{@{}llcccccc@{}}
    \toprule
    Size & Model & HellaSwag & LAMBADA & PIQA & ARC-Easy & Average & $\Delta$ average \\
    \midrule
    \multirow{2}{*}{30M} & GPT-2 & 26.4 & 9.2 & 54.8 & 31.6 & 30.50 & --- \\
    & Per-token width, ReLU & 26.7 & 9.8 & 55.3 & 31.5 & 30.84 & $+0.33 \pm 0.27$ \\
    \midrule
    \multirow{2}{*}{51M} & GPT-2 & 26.5 & 12.6 & 55.9 & 33.0 & 32.01 & --- \\
    & Per-token width, ReLU & 26.5 & 12.8 & 56.1 & 34.1 & 32.38 & $+0.37 \pm 0.25$ \\
    \midrule
    \multirow{2}{*}{124M} & GPT-2 & 27.1 & 18.6 & 57.9 & 36.4 & 34.99 & --- \\
    & Per-token width, ReLU & 27.1 & 19.2 & 58.3 & 37.6 & 35.55 & $+0.56 \pm 0.35$ \\
    \midrule
    \multirow{2}{*}{350M} & GPT-2 & 31.1 & 31.5 & 62.2 & 43.8 & 42.16 & --- \\
    & Per-token width, ReLU & 32.1 & 31.8 & 63.4 & 45.4 & 43.19 & $+1.03 \pm 0.45$ \\
    \midrule
    \multirow{2}{*}{774M} & GPT-2 & 37.4 & 39.4 & 65.4 & 49.3 & 47.86 & --- \\
    & Per-token width, ReLU & 38.7 & 42.0 & 65.9 & 49.7 & 49.11 & $+1.25 \pm 0.41$ \\
    \midrule
    \multirow{2}{*}{124M} & GPT-2, LLaMA block & 27.1 & 19.9 & 58.1 & 37.3 & 35.62 & --- \\
    & Per-token width, LLaMA block & 27.4 & 21.1 & 58.3 & 37.4 & 36.03 & $+0.41 \pm 0.21$ \\
    \bottomrule
  \end{tabular}
\end{table*}

\textbf{Training duration.} Only two single-seed runs exceeded 119 tokens per parameter, and both had loss spikes
(\cref{fig:regime}). On WikiText-103, the large compute multipliers at 32k steps ($\geq 1.9$\x) mostly reflect
GPT's loss curve flattening after about 27 passes over the data. The loss gap at 32k steps ($-0.031$) is smaller
than at 8k. Our experiments leave open whether routed capacity helps more as the token budget grows, as MoE scaling
studies have found \citep{krajewski2024finegrained}.

\textbf{Downstream scope.} Below 350M, HellaSwag accuracy is 26--27\%, against 25\% chance. The average gain from per-token width at 30M--124M is just
0.3--0.6 percentage points, about one standard error.

We evaluated the contextual router on downstream tasks. At 350M and 774M it outperforms GPT-2 on all four standard tasks, with average gains of 1.0 and
1.2 points, respectively. Across ARC-Challenge, WinoGrande and SciQ, gains average about 0.5 points at 350M and 0.2 at 774M.
Accuracy on ARC-Challenge and WinoGrande stays near chance at every size.

\textbf{Fixed tables.} After the main experiments, we scored the 350M table models of \cref{tab:tables} on the
same four tasks (\cref{tab:downstream_tables}). This check was not prespecified and covers two seeds. The learned
table scores higher than GPT-2 on every task in both seeds, gaining 0.84 and 0.85 points on the average against 1.55
and 0.84 for the router. These tables used 3.3--4.3\% more training FLOPs than the routers.
The frequency shuffle gains 0.17 and 0.40 points at its selected checkpoints and 0.41 and 0.40 at the table's step,
so the table leads it by 0.43--0.67 points per seed. That is about one standard error of a single run's average, and
in seed 2001 the table scores higher on only two of the four tasks. At 124M, where HellaSwag is near chance,
we scored the models of seed 2000 and of the L40S copy of seed 2002, including three learned-table runs: two at
seed 2000, one of them from the second 124M control (\cref{app:table}), and one at seed 2002. Relative to
GPT-2 of the same seed, the learned tables gained 0.45 points on average (0.03 to 0.83), against 0.38 for the
router, 0.19 for the frequency shuffle and $-0.48$ for hash routing, each averaged over seeds 2000 and 2002 (the
router gains 0.56 over the three seeds of \cref{tab:downstream_ladder}). Both matched permutations lost 0.06, and
seed 2002 trained on seed 2000's table gained 0.63. The two table runs at seed 2000 differ by 0.47 points, so gaps
of this size between single runs are within run-to-run noise.

\begin{table*}[tp]
  \caption{\figtitle{At 350M the learned table also beats GPT-2 on all four zero-shot tasks.}
  A retrospective check, not prespecified: the 350M models of \cref{tab:tables} (seeds 2000 and 2001) at their
  selected checkpoints, scored as in \cref{tab:downstream_ladder}. Steps are given per seed. Accuracy in \%,
  averaged over the two seeds. $\Delta$: four-task average minus GPT-2 of the same seed, mean (per seed). The
  router's two-seed gain differs from its three-seed gain in \cref{tab:downstream_ladder} (1.03). One run's average
  has a binomial standard error of about 0.4 points. The last row uses the shuffle's checkpoint at the table's step.}
  \label{tab:downstream_tables}
  \centering
  \small
  \setlength{\tabcolsep}{5pt}
  \begin{tabular}{@{}llccccll@{}}
    \toprule
    Model & Steps & HellaSwag & LAMBADA & PIQA & ARC-Easy & Average & $\Delta$ average \\
    \midrule
    GPT-2 & 13,500 / 14,386 & 31.3 & 31.5 & 62.3 & 43.4 & 42.14 & --- \\
    Contextual router & 14,000 / 14,382 & 32.3 & 31.9 & 63.6 & 45.5 & 43.33 & $+1.20$ ($+1.55$, $+0.84$) \\
    Learned table & 14,382 / 14,382 & 31.8 & 32.3 & 62.9 & 44.9 & 42.98 & $+0.84$ ($+0.84$, $+0.85$) \\
    Frequency shuffle & 14,000 / 14,382 & 31.8 & 31.4 & 61.8 & 44.7 & 42.42 & $+0.28$ ($+0.17$, $+0.40$) \\
    Shuffle, table's step & 14,382 / 14,382 & 31.9 & 31.7 & 61.9 & 44.7 & 42.54 & $+0.40$ ($+0.41$, $+0.40$) \\
    \bottomrule
  \end{tabular}
\end{table*}

\subsection{Learning rate, FineWeb-Edu, LLaMA blocks and MoE}

\Cref{tab:robust} repeats the 51M and 124M comparisons on FineWeb-Edu and with LLaMA blocks.

\begin{table}[tp]
  \caption{\figtitle{On FineWeb-Edu and with LLaMA blocks, per-token width still beats GPT-2 in every seed.}
  Full-validation loss at 20 tokens per GPT parameter, 3 seeds, $\Delta$ paired by seed, peak learning rate
  $3{\times}10^{-4}$. The LLaMA block uses RoPE, RMSNorm and SwiGLU.
  Its dense FFN has 1.6\% fewer projection parameters than GPT-2 at 51M
  and the same number at 124M.}
  \label{tab:robust}
  \centering
  \small
  \setlength{\tabcolsep}{3pt}
  \begin{tabular}{@{}llccc@{}}
    \toprule
    Setting & Size & GPT-2 & Per-token & $\Delta$ \\
    \midrule
    FineWeb-Edu & 51M & 3.687 & 3.624 & $-0.063 \pm 0.016$ \\
    & 124M & 3.293 & 3.233 & $-0.060 \pm 0.003$ \\
    \midrule
    LLaMA block & 51M & 3.701 & 3.664 & $-0.037 \pm 0.019$ \\
    & 124M & 3.334 & 3.285 & $-0.049 \pm 0.003$ \\
    \bottomrule
  \end{tabular}
\end{table}

\begin{table}[tp]
  \caption{\figtitle{Per-token width leads GPT-2 at every learning rate we tried, from 30M to 350M.} OpenWebText, 20
  tokens per GPT parameter, full-validation loss, 2 seeds ($3{\times}10^{-4}$: the ladder's 3; 350M at $6{\times}10^{-4}$--$2.4{\times}10^{-3}$: 1),
  $\Delta$ paired by seed. $^\ddagger$GPT-2 seed 2000 became unstable after
  step 4,500 and did not recover. We report spikes and restarts in the text.}
  \label{tab:lr}
  \centering
  \small
  \setlength{\tabcolsep}{4pt}
  \begin{tabular}{@{}lcccc@{}}
    \toprule
    Size & Peak rate & GPT-2 & Per-token & $\Delta$ \\
    \midrule
    51M & $1.5{\times}10^{-4}$ & 4.071 & 4.013 & $-0.058 \pm 0.008$ \\
    51M & $3{\times}10^{-4}$ & 3.809 & 3.756 & $-0.054 \pm 0.006$ \\
    51M & $6{\times}10^{-4}$ & 3.653 & 3.598 & $-0.055 \pm 0.013$ \\
    51M & $1.2{\times}10^{-3}$ & 3.568 & 3.512 & $-0.056 \pm 0.009$ \\
    51M & $2.4{\times}10^{-3}$ & 3.520 & 3.463 & $-0.057 \pm 0.007$ \\
    51M & $4.8{\times}10^{-3}$ & 3.488 & 3.430 & $-0.058 \pm 0.016$ \\
    51M & $9.6{\times}10^{-3}$ & 3.489 & 3.443 & $-0.046 \pm 0.009$ \\
    \midrule
    30M & $3{\times}10^{-4}$ & 4.091 & 4.024 & $-0.068 \pm 0.023$ \\
    30M & $2.4{\times}10^{-3}$ & 3.785 & 3.759 & $-0.026 \pm 0.020$ \\
    30M & $4.8{\times}10^{-3}$ & 3.852$^\ddagger$ & 3.753 & $-0.099 \pm 0.076$ \\
    \midrule
    124M & $3{\times}10^{-4}$ & 3.421 & 3.359 & $-0.062 \pm 0.005$ \\
    124M & $6{\times}10^{-4}$ & 3.301 & 3.236 & $-0.065 \pm 0.011$ \\
    124M & $1.2{\times}10^{-3}$ & 3.215 & 3.160 & $-0.055 \pm 0.012$ \\
    124M & $2.4{\times}10^{-3}$ & 3.180 & 3.116 & $-0.064 \pm 0.005$ \\
    124M & $4.8{\times}10^{-3}$ & 3.178 & 3.116 & $-0.063 \pm 0.017$ \\
    \midrule
    350M & $3{\times}10^{-4}$ & 2.932 & 2.890 & $-0.042 \pm 0.004$ \\
    350M & $6{\times}10^{-4}$ & 2.876 & 2.829 & $-0.046$ \\
    350M & $1.2{\times}10^{-3}$ & 2.856 & 2.815 & $-0.041$ \\
    350M & $2.4{\times}10^{-3}$ & 2.852 & 2.819 & $-0.033$ \\
    350M & $4.8{\times}10^{-3}$ & 2.845 & 2.788 & $-0.056 \pm 0.008$ \\
    \bottomrule
  \end{tabular}
\end{table}

\textbf{Learning rates.} At 51M GPT-2 stops improving after $4.8{\times}10^{-3}$
and routed loss rises. A quadratic in log rate through the top three rates puts
their minima near $6.6{\times}10^{-3}$ and $5.6{\times}10^{-3}$. Both curves
are nearly flat at 124M from $2.4{\times}10^{-3}$ to $4.8{\times}10^{-3}$.
The highest tested rate was best for the router at 30M and for both models
at 350M, where GPT-2 improved by 0.004 in seed 2000.

We used H100s at 350M for seed 2000 at $6{\times}10^{-4}$ and
$4.8{\times}10^{-3}$ and at 30M for $2.4{\times}10^{-3}$ and $4.8{\times}10^{-3}$.
The 51M runs at $4.8{\times}10^{-3}$ and $9.6{\times}10^{-3}$ used A100s.
The others used L40S GPUs. Restarts exposed 30\% and 29\% of the batches
before the selected checkpoint to possible repetition at 51M ($4.8{\times}10^{-3}$)
and 350M ($2.4{\times}10^{-3}$), respectively, for routed seed 2000 (\cref{tab:resumes}).

We retained every run. At 30M and $4.8{\times}10^{-3}$, GPT-2 seed 2000 became
unstable and did not recover. Its periodic validation loss rose from 3.89 at step
4,500 to 4.35 at the last step (6,091). Logged gradient norms first exceeded 10 at
step 4,840. We score the checkpoint selected at step 4,500. This run is separate
from the one behind the hollow marker in \cref{fig:owt_ladder} (GPT-2 774M,
seed 2000), which spiked once at step 8,710 and recovered.

Three other sweep runs had a single logged norm above 10. They are the 124M router
at $4.8{\times}10^{-3}$ (seed 2001, step 380) and GPT-2 350M at $6{\times}10^{-4}$
and $2.4{\times}10^{-3}$ (seed 2000, steps 1,900 and 10,010).

\textbf{Sensitivity to the default rate.} We chose the default OpenWebText peak rate of $3{\times}10^{-4}$ for GPT-2's stability at
124M (\cref{sec:setup}). This rate is low for smaller models. At 51M, raising the rate to $4.8{\times}10^{-3}$
reduced GPT-2's loss by 0.32\nats. Doubling it to $9.6{\times}10^{-3}$ gave no further improvement
(\cref{tab:lr}).

At 51M, the loss gap between per-token width and GPT-2 was $-0.058$ to $-0.054$ across rates from
$1.5{\times}10^{-4}$ to $4.8{\times}10^{-3}$. At $9.6{\times}10^{-3}$, above the best rate for per-token width,
the gap narrowed to $-0.046$. At 30M, the gap was $-0.026 \pm 0.020$ at GPT-2's best rate
($2.4{\times}10^{-3}$). Per-token width still had lower loss in both seeds.

A uniform 1.5\x\ FFN matches the parameter count of per-token width. At 51M and $4.8{\times}10^{-3}$, it improved
on GPT-2 by 0.021\nats\ over three seeds, or 0.025 on the two seeds shared with per-token width, which gained 0.060 on the
same GPUs (\cref{tab:tuned}).

\textbf{MoE at tuned rates.}\label{app:moe_lr} At 51M we also train the six-expert top-4 MoE
without a router $z$-loss at peak rates
$2.4{\times}10^{-3}$, $4.8{\times}10^{-3}$ and $9.6{\times}10^{-3}$ (2 seeds, A100 GPUs), and, because its best rate in
that grid was the lowest, at $1.2{\times}10^{-3}$, added after the first results. Its full-validation loss is 3.554, 3.538,
3.644 and 3.549 from $1.2{\times}10^{-3}$ to $9.6{\times}10^{-3}$ (means of 2 seeds), so its best rate,
$2.4{\times}10^{-3}$, lies inside the grid, where it trails per-token width at its best rate ($4.8{\times}10^{-3}$,
3.430 on the same GPUs) by 0.108, though one of the two per-token runs behind that 3.430 resumed partway
(\cref{tab:lr,tab:resumes}). Its results vary at the higher rates. At $9.6{\times}10^{-3}$, its two seeds differ by 0.126, and at
$4.8{\times}10^{-3}$, one seed's validation loss rose from 3.715 to 3.740 between steps 3,250
and 4,000. We report this as a property of our MoE recipe at high rates, which other recipes or parameterizations may
avoid.

\textbf{MoE at 350M.}\label{app:moe350} At 350M (20 tok/p, peak rate $3{\times}10^{-4}$, seeds 2000 and 2001), the
six-expert top-4 MoE with matched FFN projection parameters and target projection FLOPs reaches 2.914 and 2.912, against 2.888 and 2.889 for
per-token width. It trails by 0.026 and 0.023 (mean 0.024), past the 0.010 in both seeds that we set in advance for a
lead, and gains $-0.019$ and $-0.014$ over GPT-2 against $-0.045$ and $-0.038$. The MoE ran on another cluster's L40S
GPUs. The 51M routers trained on both clusters differ by 0.002 and 0.005.
The planned second hardware check with a 51M MoE did not run.
On the four
zero-shot tasks of \cref{tab:downstream_ladder}, scored the same way, the MoE averages 42.4 and 42.5 against 43.9 and
42.7 for per-token width, a lead of 0.9 points that is positive in both seeds, past the 0.5 we set in advance.

\begin{table*}[tbp]
  \caption{\figtitle{On WikiText-103 per-token width is worth 1.4--1.5\x\ GPT's training compute at 8k steps, and
  neither extra parameters nor a gate explains it; with longer training the loss gap shrinks but the multiplier rises.}
  Full-validation loss and word-level test perplexity, 3 seeds ($\pm$1 SD; $\Delta$ paired by seed). Compute: training FLOPs
  relative to GPT's. Inference FLOPs target GPT's except for the 1.5\x\ FFN (1.17\x).
  The multiplier estimates GPT's compute to reach the same loss per unit of the method's
  (\cref{sec:setup}). $^\ast$Same FFN projection parameters and target projection FLOPs as per-token
  width. ``$\geq$'': bounded by GPT's largest budget (64k steps: 2.942, word perplexity 28.0). The multipliers rise
  with training length because GPT's own curve flattens.}
  \label{tab:wikitext}\label{tab:wikitext_long}
  \centering
  \small
  \setlength{\tabcolsep}{4.5pt}
  \begin{tabular}{@{}lcccccc@{}}
    \toprule
    Model & Params & Compute & Loss & $\Delta$ vs GPT & Multiplier & Word PPL \\
    \midrule
    \multicolumn{7}{@{}l}{\emph{8k steps}} \\
    GPT & 64M & 1.00\x & $3.153 \!\pm\! 0.007$ & --- & 1.00\x & 35.3 \\
    Per-token width, ReLU & 76M & 0.96\x & $3.103 \!\pm\! 0.005$ & $-0.050 \!\pm\! 0.012$ & $1.38{\times} \!\pm\! 0.04$ & 33.6 \\
    Per-token width, top-$k$ & 76M & 1.00\x & $3.131 \!\pm\! 0.010$ & $-0.022 \!\pm\! 0.007$ & $1.14{\times} \!\pm\! 0.07$ & 34.5 \\
    No base slice (ReMoE-style) & 76M & 0.91\x & $3.102 \!\pm\! 0.002$ & $-0.052 \!\pm\! 0.005$ & $1.48{\times} \!\pm\! 0.03$ & 33.6 \\
    MoE, 6 experts, top-4$^\ast$ & 76M & 1.00\x & $3.118 \!\pm\! 0.004$ & $-0.035 \!\pm\! 0.004$ & $1.23{\times} \!\pm\! 0.03$ & 34.1 \\
    MoE, 2 experts, top-1 & 89M & 1.00\x & $3.125 \!\pm\! 0.007$ & $-0.028 \!\pm\! 0.014$ & $1.18{\times} \!\pm\! 0.05$ & 34.4 \\
    GPT, 1.5\x\ FFN, fewer steps & 76M & 1.00\x & $3.147 \!\pm\! 0.004$ & $-0.006 \!\pm\! 0.005$ & $1.04{\times} \!\pm\! 0.02$ & 35.3 \\
    GPT, 1.5\x\ FFN, same steps & 76M & 1.17\x & $3.119 \!\pm\! 0.007$ & $-0.034 \!\pm\! 0.014$ & --- & 34.2 \\
    Gated GPT FFN, nothing skipped & 64M & 1.00\x & $3.151 \!\pm\! 0.011$ & $-0.002 \!\pm\! 0.017$ & $1.02{\times} \!\pm\! 0.05$ & 35.3 \\
    \midrule
    \multicolumn{7}{@{}l}{\emph{16k steps}} \\
    GPT & 64M & 1.00\x & $3.033$ & --- & 1.00\x & 31.0 \\
    Per-token width, ReLU & 76M & 0.97\x & $3.002$ & $-0.032 \!\pm\! 0.005$ & $1.50{\times} \!\pm\! 0.12$ & 30.1 \\
    Per-token width, top-$k$ & 76M & 1.00\x & $3.014$ & $-0.020 \!\pm\! 0.007$ & $1.26{\times} \!\pm\! 0.06$ & 30.3 \\
    MoE, 2 experts, top-1 & 89M & 1.00\x & $3.002$ & $-0.031 \!\pm\! 0.003$ & $1.45{\times} \!\pm\! 0.07$ & 30.0 \\
    \midrule
    \multicolumn{7}{@{}l}{\emph{32k steps}} \\
    GPT & 64M & 1.00\x & $2.975$ & --- & 1.00\x & 29.0 \\
    Per-token width, ReLU & 76M & 0.98\x & $2.944$ & $-0.031 \!\pm\! 0.007$ & $\geq 1.93\x$ & 28.2 \\
    MoE, 2 experts, top-1 & 89M & 1.00\x & $2.944$ & $-0.031 \!\pm\! 0.008$ & $\geq 1.88\x$ & 28.3 \\
    No base slice (ReMoE-style) & 76M & 0.95\x & $2.942$ & $-0.033 \!\pm\! 0.007$ & $\geq 2.00\x$ & 28.1 \\
    \bottomrule
  \end{tabular}
\end{table*}

\subsection{WikiText-103}
\label{app:wikitext}

\Cref{tab:wikitext} gives the comparisons at 8k, 16k and 32k steps. GPT needs 1.4--1.5\x\ its training compute to
match per-token width at 8k--16k steps; at 32k steps the ratio rises to at least 1.93\x\ because GPT's own curve flattens
(its 64k-step run gains 0.033). At 8k steps extra parameters help more when each token uses a subset. Per-token
width with pools of 1.5\x\ to 4\x\ GPT's FFN units (76M to 139M parameters; \cref{tab:configs}) gains 0.050 to 0.112,
with diminishing returns (0.054 from 1.5\x\ to 3\x, 0.008 from 3\x\ to 4\x), as routed parameters do in MoE scaling
laws \citep{clark2022unified}, whereas a dense FFN 1.5\x\ as wide, which every token pays for, gains
0.006 at the same compute.

\subsection{GPT-2 at 1.3B}
\label{app:gpt1p3b}

We tried to extend the ladder to 1.3B parameters (24 layers, width 2,048,
16 heads of dimension 128, 20 tokens per GPT parameter, 53.3k steps).
The routed model completed training at peak rate $2{\times}10^{-4}$
(validation loss 2.5738, gradient norm about 0.21). It resumed at steps 23k
and 46k, so about half the batches before the selected checkpoint at 51k
could have repeated (\cref{tab:resumes}). This run provides evidence about
stability only.

Dense GPT-2 diverged at $2{\times}10^{-4}$, with gradients rising from 17.5k
and diverging at 19k. At $1.4{\times}10^{-4}$ a run initialized from scratch
resumed at step 22k on eight GPUs after starting on four. Gradients rose from
22k and diverged at 24.8k. A separate continuation from 16k diverged at 21.9k.
At $1{\times}10^{-4}$ the median gradient norm stayed near 0.3 until 32k and
then rose to about 1. After a resume at 42k, one logged gradient norm reached
11.4 at 43.1k (81\% of training) and validation loss rose by about 0.04. We
stopped the run there. It had not diverged.

AdamW scales both the normalized update and weight decay by the learning
rate $\eta_t$. Lowering the peak rate delayed instability. Gradients began
to rise at similar values of $\sum_t \eta_t$ at all three rates (2.5--2.9),
and the runs that diverged at the two higher rates did so at 2.8--3.3.

One option is to normalize queries and keys within each attention head
\citep{henry2020qknorm,dehghani2023vit22b,wortsman2024smallscale} (+6,144 parameters, 0.0005\% of 1.3B). This changes
the GPT-2 block used through 774M and in the 1.3B routed run, so we treat
the modified model separately. We did not run this variant. No dense run at
1.3B finished, so we have no complete comparison at that size.

\textbf{Signs of instability.} In every dense GPT-2 divergence we inspected (124M at $6{\times}10^{-4}$,
1.3B), the first block's FFN writes a large common-mode vector into the residual stream and the second block's
query--key logits grow along it, with no warning in the validation loss, whereas in per-token width that vector comes
almost entirely from the ungated base slice, half as wide as GPT-2's first-block FFN.

\section{Routing information and the gain}
\label{app:law}

How closely do capacity and token identity track the gain? We fit a descriptive
model on two corpora (WikiText-103 at 64M and OpenWebText at 51M). It misses both prospective tests, including
a fourfold overestimate for hash routing. We draw no causal or scaling
conclusions from this fit.

\begin{figure}[tbp]
  \centering
  \includegraphics[width=\columnwidth]{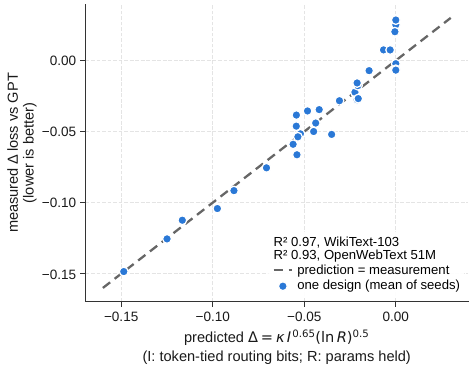}
  \caption{\figtitle{The fit tracks variation among the 32 designs used to
  estimate it.} Each point compares a measured loss difference from GPT with
  $\Delta=\kappa I^{0.65}(\ln R_{\rm GPT})^{0.5}$, with a separate $\kappa$
  for each corpus (16 designs per corpus). The axis abbreviates $R_{\rm GPT}$
  as $R$, not the $R$ of \cref{sec:capacity}. Two designs outside the fit illustrate its limits. For hash routing
  and the frequency shuffle (\cref{app:table}), the predictions were
  $-0.078$ and $-0.071$, versus $-0.019$ and $-0.031$ observed.}
  \label{fig:law}
\end{figure}

\textbf{Measurement.} We score non-overlapping validation windows of 1,024 tokens,
239 on WikiText-103 (245k tokens) and 1,000 on OpenWebText (1.0M tokens).
For each position and layer, the routing pattern $P$ records the open ReLU
groups after chunk sharing, the top-$k$ bit at the calibrated threshold,
or the chosen MoE experts.

We estimate pattern entropy $H(P)$ and mutual information $I(X;P)$ with
the input token $X$ in bits per layer. We keep the 4,096 most frequent types
separate and pool the rest. From the plug-in estimate of $I$ we subtract
its value after shuffling tokens, about 0.04 bits on OpenWebText and 0.16
on WikiText-103 for four groups, more for wider pools. Dense models and the
gated GPT FFN use $I=0$. Losses in the fit average three seeds. Two OpenWebText designs come from earlier experiments on trimming gates at inference. In the trim-trained 51M model, half the training sequences keep only a random fraction of their strongest open gates. In base-path distillation, a base-only pass on 1 in 16 micro-batches learns to match the routed pass. For the trim-trained model, routing measurements cover only seed 2000.

\textbf{Fit.} Let $R_{\rm GPT}$ be the number of parameters held divided
by GPT's parameter count. This denominator stays fixed even for models
that activate fewer parameters per token. For each corpus we fit the
validation loss difference in nats per token by least squares (\cref{fig:law}).
\begin{equation}
  \label{eq:routing-fit}
  \widehat{\Delta}=\kappa I^a(\ln R_{\rm GPT})^b .
\end{equation}
We set the prediction to zero for $I\leq 0$ or $R_{\rm GPT}\leq 1.001$.
This is a modeling assumption. We search $a$ from 0.30 to 1.50 and $b$
from 0.10 to 1.20 in increments of 0.05. We report centered
$R^2=1-\sum(\Delta-\widehat{\Delta})^2/\sum(\Delta-\bar\Delta)^2$
and 95\% intervals from 1,000 bootstrap resamples of designs.

\begin{itemize}
\item WikiText-103 (8k steps) gives $a=0.70$ $[0.50,0.80]$,
$b=0.50$ $[0.35,0.75]$ and $R^2=0.97$.
\item OpenWebText 51M (20 tokens per parameter) gives $a=0.60$
$[0.40,1.50]$, $b=0.55$ $[0.20,1.00]$ and $R^2=0.93$.
The interval for $a$ reaches the upper grid limit.
\end{itemize}

Sharing $a=0.65$ and $b=0.50$ gives the same rounded $R^2$ values with
$\kappa=-0.079$ and $-0.095$. Capacity alone ($\kappa\ln R_{\rm GPT}$)
gives $R^2=0.76$ and $0.59$, and routing alone ($\kappa I$) gives
$0.79$ and $0.81$. Among routed designs, $I$ and $\ln R_{\rm GPT}$
correlate at 0.57 and 0.55. Near log ratios of 0.18 and 0.15, $I$
ranges from zero to 1.96 and 1.89 bits, respectively.

Fitting the exponents on WikiText-103 and setting $\kappa$ from per-token
width on OpenWebText gives $R^2=0.925$ (RMSE 0.014) on the other
15 OpenWebText designs. The reverse gives $0.91$ (RMSE 0.010).
Large errors include the two-expert MoE on OpenWebText ($-0.024$
predicted, $-0.052$ observed) and base-path distillation ($-0.057$
versus $-0.038$).

Five of 16 OpenWebText designs have higher mean loss than GPT.
The wider dense FFN (1.5\x) trains on fewer tokens ($+0.025$).
All four chunk lengths lose ground. At 256 and 1,024 tokens, only
25--34\% of the groups open and loss rises by 0.020 and 0.028.

\textbf{Routing granularity.} $I$ is capped by the number of patterns a layer's routing can take (1 bit for top-$k$
and the two-expert MoE, 4 bits for four ReLU groups), so it partly measures routing granularity. Replacing $I$ by the
pattern entropy $H(P)$, or by $B_\text{route}$, the bits of routing decision per token ($\log_2$ of the possible patterns, divided
by the chunk length), gives $R^2 = 0.97$ and $0.95$ on WikiText-103 against $0.97$ for $I$, but $0.88$ and $0.90$ on
OpenWebText against $0.93$. Leave-one-design-out errors rank the same way (WikiText-103: $I$ 0.0078, $H$ 0.0079, $B_\text{route}$
0.0111; OpenWebText: $I$ 0.0167, $B_\text{route}$ 0.0193, $H$ 0.0207), and adding $H$ or $B_\text{route}$ to $I$ improves neither fit. Without
the 2--4\x\ pools, which carry much of the variance, $I$ gives $R^2 = 0.88$ and $0.82$ ($H$: 0.89 and 0.71; $B_\text{route}$: 0.86
and 0.80). On WikiText-103 the designs change granularity and token-tied routing together, so the data cannot
separate them. However, on OpenWebText, chunked routing keeps the pattern entropy (1.9 bits at 16 tokens per decision) while
$I$ falls to 0.07 bits. The gain vanishes and $I$ fits better.

\textbf{Prospective tests.} Before training two more OpenWebText 51M
designs (3 seeds each), we recorded predictions from an earlier fit
with $(a,b)=(0.6,0.5)$ and $\kappa=-0.0998$.

\begin{itemize}
\item For a 4\x\ pool with one decision per 16 tokens
($R_{\rm GPT}=1.99$), we assumed $I\approx 0.11$ bits and predicted
$\Delta=-0.022$. Capacity alone predicted $-0.142$, near the
per-token pool's $-0.148$. We observed $+0.002\pm0.002$.
Using the measured $I=0.12$ bits (two seeds) gives $-0.023$,
a miss of 0.025. The fit anticipated much of the reduction in gain
but missed the sign of the mean.
\item Hash routing fixes the gates by token ID without a density penalty
(1.5\x\ pool, half the extension groups open on average).
It gives $I=3.14$ of $H=3.93$ bits per layer, more information than
any learned router we measured. The predicted gain of $-0.078$
exceeded the learned router's $-0.054$. The observed difference was
only $-0.019\pm0.008$.
\end{itemize}

\textbf{Frozen tables.} At 51M the router gives 1.76 bits per layer,
another seed's table 2.63, hash routing 3.14 and one decision per
16 tokens 0.07. For the learned table and its frequency shuffle,
$I$ rounds to 2.73 bits, just above the largest value in the fit
(2.66 for the 4\x\ pool). Both receive a prediction of $-0.071$,
yet the measured differences are $-0.054$ and $-0.031$
(\cref{tab:owt51}). The fit omits which tokens get which masks
(\cref{tab:tables,app:table}).

\section{Restarts, hardware and seed sensitivity}
\label{app:audit}

\textbf{Resumed runs.} By default, a restart reloads the checkpoint but reseeds each GPU's batch sampler,
so early training windows can recur (\cref{tab:hparams}). The corrected 350M runs in \cref{tab:tables}
instead reconstruct sampler state. We retain the first copies in \cref{app:table} for comparison.
We audited the available training logs. \Cref{tab:resumes} reports nominal exposure at the kept checkpoints.
Exposure measures the share of draws at risk under a reset. Actual overlap depends on rank, prefetch
and evaluation draws. It gives no direction of change in loss.

\textbf{Sensitivity at 774M.} We use a rule set before the corrected 350M results. The largest absolute
loss change per unit of nominal exposure among the four 350M comparisons is
$0.007419/(5000/14000)=0.02077$ (seed 2001's table). This calibration includes the hardware change.
Only the routed 774M runs resumed. Their exposure at the kept checkpoints was 3.3\%, 7.7\% and 0\%
for seeds 2000--2002 (seed 2002 kept the H200-trained checkpoint it resumed from, at 85.0\% of the dense budget).
We conservatively use the larger of kept and endpoint exposures: $2417/31417$, twice, and $3417/31417$.
If the absolute change per unit exposure is at most the 350M maximum, the leads over GPT-2 lie in
$[0.03402,0.03722]$, $[0.03554,0.03873]$ and $[0.02656,0.03108]$, and their mean, 0.03386, lies
in $[0.03204,0.03568]$.
Charging each seed the full 0.00742 adverse shift regardless of exposure leaves leads of 0.02820,
0.02972 and 0.02140. These scenarios give neither confidence intervals nor guaranteed bounds. We leave the observed losses unchanged.

As a separate sensitivity check, fitting the 20-token-per-parameter curves through 350M only gives
log--log slopes of $-0.06715$ for GPT-2 and $-0.06749$ for per-token width. Across the four sizes
the corresponding compute multipliers are 1.24--1.33\x\ (\cref{sec:setup}).

\begin{table*}[tp]
  \caption{\figtitle{Runs with sampler resets before the kept checkpoint.} Share is the nominal fraction
  of training up to that checkpoint exposed to repeated batches. Partners indicates whether the comparison
  runs also resumed before their kept checkpoints. $^\ast$The first copies are retained for sensitivity
  analysis. $^\dagger$This copy's GPT-2 run is also the seed-2000 reference for the U-shaped row of \cref{tab:owt124}. The 350M reruns in \cref{tab:tables} restored each sampler (\cref{app:table}). Every other audited run
  trained without a sampler reset before its kept checkpoint.}
  \label{tab:resumes}
  \centering
  \small
  \setlength{\tabcolsep}{4pt}
  \begin{tabular}{@{}llcccc@{}}
    \toprule
    Run & Reported in & Resumed at & Kept & Share & Partners \\
    \midrule
    350M table and shuffle, seed 2000$^\ast$ & \cref{app:table} (sensitivity) & 9.5k & 14k & 32\% & no \\
    350M table and shuffle, seed 2001$^\ast$ & \cref{app:table} (sensitivity) & 5k & 14k & 36\% & no \\
    774M per-token width, seed 2000 & \cref{tab:owt}, \cref{fig:owt_ladder} & 29k & 30k & 3.3\% & no \\
    774M per-token width, seed 2001 & \cref{tab:owt}, \cref{fig:owt_ladder} & 29k & 31.4k & 7.7\% & no \\
    1.3B per-token width & \cref{app:owt} (stability only) & 23k, 46k & 51k & about half & -- \\
    51M per-token, $4.8{\times}10^{-3}$, seed 2000 & \cref{tab:lr}, \cref{app:moe_lr} & 3.5k & 5k & 30\% & no \\
    350M per-token, $2.4{\times}10^{-3}$, seed 2000 & \cref{tab:lr} & 10k & 14k & 29\% & no \\
    51M router on A100s, seed 2000 & \cref{app:transfer} (30M table) & 4.25k & 5k & 15\% & no \\
    124M A100 copy of seed 2000 (5 runs) & \cref{app:table}; GPT-2 also \cref{tab:owt124}$^\dagger$ & 3--4.75k & 4.75--5k & 5--37\% & all \\
    \bottomrule
  \end{tabular}
\end{table*}

\textbf{Hardware.} Each comparison pairs runs on the same GPU type unless the paragraph reporting it says otherwise.
The first copies of the 350M table and shuffle runs, kept as a sensitivity check, moved from L40S to A100 GPUs partway, while their references trained on
L40S only. The 350M MoE and the learned MoE behind the corpus-statistics MoE table ran on L40S GPUs in a different cluster from the runs they are compared with. The 124M table rows pair each seed on its own GPUs (seed 2000 on L40S, seeds
2001 and 2002 on A100s), while their donors all trained on L40S GPUs (\cref{app:table}). For scale, the 51M routers we trained on both L40S clusters differ by 0.002 and 0.005, and
copies of the same 51M runs on L40S and A100 GPUs differ by up to 0.003 in the gain over GPT-2 (one of those A100 runs
resumed partway).

\textbf{Seed sensitivity.} Most settings have three seeds, so the 95\% $t$ intervals of \cref{tab:tables} are wide, and
we apply the absolute loss thresholds to seed means. The 124M row sits closest to its line: dropping one seed at a time
puts the table's gap to the router at 0.0075, 0.0102 and 0.0096 (without seeds 2000, 2001 and 2002), so whether the
table clears 0.010 depends on seed 2001. Across these omissions, recovery
ranges from 84.1\% to 87.4\%.

At 51M, two further seeds (2003 and 2004) of the router, table, shuffle and uniform redraw, beyond the three seeds that \cref{tab:tables} reports, give a retrospective check: over five seeds the table
trails the router by 0.0002 ($[-0.0018, +0.0022]$; 99.6\% of the gain kept), the shuffle trails the table by 0.022
($[0.018, 0.026]$) and the uniform redraw by 0.018 ($[0.012, 0.025]$), each positive in all five seeds.
Scored on WikiText-103's test split without training on it, the same five models give shuffle minus table 0.040
($[0.009, 0.072]$) and uniform redraw minus table 0.048 ($[0.021, 0.075]$), positive in every seed, while the
table and router differ by $-0.024$ ($[-0.052, +0.005]$). \Cref{tab:tables_seeds} gives every per-seed value behind
\cref{tab:tables}.

\textbf{Uncertainty in the table comparisons.} We fixed the criteria before seeing any results of every experiment except
the first 51M OpenWebText table runs (starred in \cref{tab:tables}), whose results preceded and informed the 0.010 tolerance.
Rows built from corpus statistics follow their own rules: the table must beat its controls by at least 0.010 on average,
with a positive difference in at least two of three seeds, and needs $D\leq 0.010$ to keep the gain, with no ceiling on $D$
for partial recovery. Both tables moved across corpora met $D\leq 0.010$. Every row marked $\dagger$ also meets $D\leq 0.030$.
We apply the criteria to means over seeds. A 0.010\nats\ gap corresponds to about 1\% higher perplexity, and
meeting this tolerance on the mean does not establish equivalence. With three seeds, most intervals are wide. The 95\% interval for $D$, the table's loss minus
the router's, includes the 0.010 threshold at 124M on OpenWebText and at 51M on FineWeb-Edu. It also includes
0.010 for transfer from FineWeb-Edu to OpenWebText, the MoE and both rows based on corpus statistics.
For both MoE rows, the 95\% interval for the shuffle penalty (shuffle $-$ table) includes zero (\cref{tab:tables}).
Each interval describes one comparison, without adjustment for the number of comparisons.

The 124M table met the criterion by just 0.0009\nats\ while using 0.8--1.7\% more training FLOPs than the router
(\cref{app:table}). It would have missed the threshold had we used the A100 replicate of seed 2000. Most table experiments used the default rate. At a tuned rate (51M, two seeds), the table
recovered 74\% of the gain.

\section{Wall-clock cost}
\label{app:wallclock}

\textbf{What a static table removes.}\label{sec:elastic}\label{sec:costs}
A table removes the routing decision and could let us fetch a layer's
weights in advance, as in pre-gated MoE \citep{hwang2023pregated}.
We have yet to demonstrate a speedup.
\Cref{tab:owt_time,tab:wallclock} report timings for contextual routing.

\textbf{Training time on WikiText-103.}
With both models on one L40S, ReLU routing takes 1.87\x\ GPT's GPU-hours
to reach the same loss at 8k steps, 1.75\x\ at 16k and 1.41\x\ at 32k,
where GPT's curve flattens. At 8k--16k steps MoE takes 1.17--1.41\x\
and top-$k$ routing 1.10--1.21\x. Our unfused kernels cost more time
despite the FLOP savings.

\textbf{Training time on OpenWebText.} We estimate how long GPT-2
would need to reach the routed model's loss (\cref{tab:owt_time}).
Both models used four L40S GPUs, deterministic kernels and no
compilation. We timed each pair within one site (compute cluster). The
table combines two L40S sites, one for 51M and 350M and the other for
774M (seeds 2000 and 2001). The 124M row averages pairs from both. Let $s$ and $q$ be the ratios of routed
to dense step time and step count, respectively.

At the target loss, GPT-2 needs $M_{\rm nom}$ times its own reference
budget. This equals the timed pairs' realized multiplier times
the ratio of routed to dense FLOPs. Step time already reflects actual
FLOP use. If dense training time scales linearly with compute, the
estimated GPU-hour ratio at equal loss is
\begin{equation}
  \label{eq:same-loss-time}
  \frac{T_{\rm routed}}{T_{\rm GPT}} \approx \frac{s q}{M_{\rm nom}} .
\end{equation}
For example, on WikiText-103, the whole-job ratio of 2.48\x\ including
evaluations gives $2.48/(1.38\times0.96)\approx1.87$, close to
the measured 1.87\x.

We average the median step time of each run, excluding step zero.
Step times vary between sets of runs. At 51M the scaling runs took
286\,ms per step for GPT-2 and 487\,ms for routing. Using the faster
timings from the learning-rate sweep instead (282 and 410\,ms, averaged
over three rates and two seeds) lowers the estimate from 1.37\x\ to
1.17\x. A later set at the default rate (282 and 423\,ms, three seeds)
gives 1.21\x. Both alternative sets ran at the other site with the same
kernel and batch settings. They also differ from each other, so we do
not attribute the spread to the site alone.

We also estimate dense training time directly from the two sizes
bracketing each target loss. We interpolate log training time as a
function of log loss. At 774M we extrapolate from the two largest
dense models. This gives ratios of 1.14--1.41\x\ (\cref{tab:owt_time}).

In the 124M L40S benchmark, compilation cuts GPT-2's step time by
about 18\% and gives no comparable improvement in routed dispatch
(\cref{tab:wallclock}). Across 51M--774M the fastest validated
dispatch costs 1.5--2.0\x\ a compiled GPT-2 step. At every size
this exceeds the break-even ratio $M_{\rm nom}/q$. The grouped
matrix multiply on these GPUs still synchronizes with the host.

\begin{table}[tbp]
  \caption{\figtitle{Routing takes more GPU-hours at equal loss on OpenWebText.}
  Timings come from the scaling runs on four L40S GPUs at 20 tokens per
  parameter. Each pair ran within one of two sites. The final columns use the FLOP fit and the dense time curve,
  respectively. We compute ratios before rounding.}
  \label{tab:owt_time}
  \centering
  \small
  \setlength{\tabcolsep}{3pt}
  \begin{tabular}{@{}lrrcccc@{}}
    \toprule
    & \multicolumn{2}{c}{ms per iteration} & & & \multicolumn{2}{c}{GPU-h vs.\ GPT-2} \\
    \cmidrule(lr){2-3} \cmidrule(lr){6-7}
    Size & GPT-2 & Routed & $s$ & $M_{\rm nom}$ & Fit & Time \\
    \midrule
    51M & 286 & 487 & 1.70 & 1.24 & 1.37 & 1.41 \\
    124M & 1,236 & 1,759 & 1.42 & 1.32 & 1.08 & 1.14 \\
    350M & 2,802 & 4,200 & 1.50 & 1.25 & 1.20 & 1.18 \\
    774M & 5,334 & 8,608 & 1.61 & 1.23 & 1.31 & 1.28 \\
    \bottomrule
  \end{tabular}
\end{table}

\begin{table}[t]
  \caption{\figtitle{Routing overhead per training step.} Time per training step relative to GPT-2 on the same hardware
  at comparable FLOPs. L40S: micro-benchmark at OpenWebText 124M shapes, batch 12, non-deterministic kernels. H100: median
  step time in the 8\x H100 OpenWebText training runs (491,520 tokens per step, deterministic kernels). A GPT-2 step
  takes 114\,ms on the L40S and 283--304\,ms on 8\x H100. Dispatching all groups at once (one gather, a grouped
  matrix multiply and one scatter per layer; same outputs) gives ReLU 1.37\x\ on the L40S (1.42\x\ group by group
  in the same run) and 1.49\x\ instead of 4.53\x\ on one H100 at batch 12, where the per-group loop is launch-bound;
  against a compiled GPT-2 it is 1.69\x\ (L40S) and 2.04\x\ (H100). With LLaMA blocks a ReLU step costs 1.22\x\ its
  dense model's.}
  \label{tab:wallclock}
  \centering
  \small
  \setlength{\tabcolsep}{3pt}
  \begin{tabular}{@{}lccc@{}}
    \toprule
    Model & Params & L40S & 8\x H100 \\
    \midrule
    GPT-2 124M & 124M & 1.00\x & 1.00\x \\
    Per-token width, ReLU & 152M & 1.40\x & 1.78--1.96\x \\
    Per-token width, top-$k$ & 152M & 1.13\x & 1.15\x \\
    MoE, 2 experts & 180M & 1.19\x & 1.42\x \\
    MoE, 6 experts, top-4 & 152M & 1.58\x & --- \\
    No base slice (ReMoE-style) & 152M & 1.57\x & --- \\
    Gated GPT-2 FFN & 124M & 1.12\x & --- \\
    \bottomrule
  \end{tabular}
\end{table}

\section{Additional ablations and negative results}
\label{app:negative}

\textbf{Is the base slice needed?} At 51M on OpenWebText, removing the always-on base and routing
every unit as in ReMoE gives $\Delta=-0.066 \pm 0.005$.
This model leads the one with the base in every seed, by 0.013 on average. OLMoE
finds a shared expert slightly harmful \citep{muennighoff2025olmoe}. At rank 32, per-token rescalings of the FFN's input projection, computed from
each token's embedding or held per token, do not measurably lower loss ($-0.001$ and $+0.009$ against a shared
rescaling, both inside our $\pm 0.010$ band), as the next paragraph details.

\textbf{Token-conditioned weights.}\label{app:tokcoef} Per-token parameters need not add width. We test two designs at
51M (3 seeds, L40S GPUs, rules fixed before the runs), each against a control that gives every token the same
coefficients. In the first, each layer's FFN input projection gains a rank-32 branch, $h_t = W_1 x_t + A\,(c_t \odot
B x_t)$, whose 32 coefficients $c_t$ a small network computes from the input token's embedding. TopLoRA
\citep{li2025toplora} fine-tunes pretrained models with this form, computing $c_t$ from the layer's input. Our branch changes loss by
$-0.001$ against the control ($-0.003$, $-0.001$ and $+0.001$ by seed), inside the band of no measurable effect
($\pm 0.010$). Frozen into a table, its coefficients come within 0.004 of the model, and shuffling that table within
frequency bins adds only 0.001, so there is no gain for a table to carry. In the second, each token holds 32
coefficients per layer of its own (12.9M parameters, of which a token uses 256), decayed toward the shared value like every matrix. It changes loss by $+0.009$, worse than the control in every seed but inside the same band. STEM
\citep{sadhukhan2026stem} scales each hidden unit by a full-width per-token table and compares at equal training tokens
(at fewer FLOPs per token) rather than equal FLOPs. Ours is a rank-32 relative at equal compute, so it does not test full-width tables.

\section{Further related work}
\label{app:related}

\textbf{Other forms of per-token compute.} Per-token compute also varies with depth
\citep{raposo2024mod,bae2025mor,graves2016act,schuster2022calm}, routed heavy branches \citep{ainslie2023colt5},
active-unit counts \citep{jin2025moepp,szatkowski2024d2dmoe,wen2025seqtopk} or activation sparsity
\citep{zhang2022moefication,liu2023dejavu}.

\textbf{Token-level capacity and random routing.} Product-key memories add parameters at nearly fixed compute
\citep{lample2019large}, and PEER retrieves a few of over a million single-neuron experts, beating dense FFNs and
coarse-grained MoEs at equal FLOPs \citep{he2024mixture}. MoLE is the mirror image of our tables: its router
and shared expert read context, but its routed experts read only token embeddings, so after training each routed expert becomes a lookup table
of outputs indexed by token \citep{jie2025mole}. Our tables instead fix which groups each token uses, and those
groups still read the token in context. A fixed, randomly initialized router on learned hidden states
also competes with learned routers \citep{chen2023sparse}, and in small translation models learned gates do no better
than random routing, which THOR replaces with experts sampled per batch plus a consistency loss
\citep{zuo2022taming}; in our pretraining runs, hash routing keeps only 20--39\% of the gain. Adaptive input
representations give frequent words more embedding capacity \citep{baevski2019adaptive}, the opposite of our ReLU routers,
which tend to give rarer tokens more FFN width. Larger input vocabularies of multi-token units
\citep{huang2025overtokenized} and offloaded $n$-gram embeddings \citep{yu2025scone} also add token-level
capacity at little extra compute. FFN units act as key-value memories whose lower-layer keys fire on shallow
patterns, often prefixes that end in the same word \citep{geva2021transformer}, consistent with routers that group units
by token. Top-$p$ routing activates more experts for harder tasks \citep{huang2024harder}; per token, subword fragments
get the most experts, which the authors attribute to ambiguous meaning, while in our ReLU routers width tracks token
rarity rather than surprisal.

%% file: chapters/tab_tables_seeds.tex
\begin{table*}[tp]
  \caption{\figtitle{Per-seed differences behind \cref{tab:tables}.}
  We report validation loss in nats per token. $D$ compares each table with the
  scored router, and the last three columns compare the frequency shuffle with the table.
  For the OpenWebText corpus table we use the stronger control, random group scores
  with the same rarity and depth terms. Each reference uses the corresponding GPU
  type. At 350M the reruns precede the first copies, which switched from L40S
  to A100 GPUs (\cref{app:table}). The 350M and high-rate settings each have two seeds.
  In the cross-seed row, seeds 2001 and 2002 use seed 2000's table. The token-only
  router learns from token embeddings. Its $D$ compares it with the contextual router.}
  \label{tab:tables_seeds}
  \centering
  \small
  \setlength{\tabcolsep}{4pt}
  \begin{tabular}{@{}llcccccc@{}}
    \toprule
    & & \multicolumn{3}{c}{$D$ by seed} & \multicolumn{3}{c}{Control $-$ table by seed} \\
    \cmidrule(lr){3-5} \cmidrule(lr){6-8}
    Table $\to$ target & GPUs & 2000 & 2001 & 2002 & 2000 & 2001 & 2002 \\
    \midrule
    OWT 51M & L40S & $-0.001$ & $+0.001$ & $-0.002$ & $+0.021$ & $+0.028$ & $+0.020$ \\
    OWT 124M & L40S, A100, A100 & $+0.012$ & $+0.007$ & $+0.008$ & $+0.011$ & $+0.017$ & $+0.023$ \\
    OWT 350M & L40S & $+0.006$ & $+0.006$ & -- & $+0.012$ & $+0.011$ & -- \\
    OWT 350M, first copies & L40S, then A100 & $+0.010$ & $+0.014$ & -- & $+0.009$ & $+0.011$ & -- \\
    FineWeb-Edu 51M & L40S & $+0.004$ & $+0.001$ & $+0.006$ & $+0.025$ & $+0.029$ & $+0.025$ \\
    LLaMA blocks, 51M & L40S & $-0.010$ & $-0.006$ & $-0.010$ & $+0.015$ & $+0.020$ & $+0.018$ \\
    Rate $4.8{\times}10^{-3}$, 51M & L40S & $+0.014$ & $+0.017$ & -- & $+0.015$ & $+0.015$ & -- \\
    MoE 6 experts top-4, 51M & A100 & $+0.002$ & $+0.020$ & $+0.022$ & $+0.037$ & $+0.021$ & $+0.010$ \\
    Another seed $\to$ OWT 51M & L40S & -- & $+0.004$ & $-0.004$ & -- & -- & -- \\
    OWT $\to$ FineWeb-Edu 51M & L40S & $+0.003$ & $+0.004$ & $+0.005$ & -- & -- & -- \\
    FineWeb-Edu $\to$ OWT 51M & L40S & $+0.004$ & $+0.001$ & $-0.008$ & -- & -- & -- \\
    30M $\to$ OWT 51M & A100 & $+0.002$ & $+0.006$ & $+0.004$ & -- & -- & -- \\
    30M $\to$ OWT 124M & L40S & $+0.015$ & $+0.010$ & $+0.018$ & -- & -- & -- \\
    Corpus statistics $\to$ OWT 51M & L40S & $+0.013$ & $+0.012$ & $+0.002$ & $+0.018$ & $+0.018$ & $+0.023$ \\
    Corpus statistics $\to$ MoE 51M & L40S & $+0.025$ & $+0.031$ & $+0.017$ & $+0.041$ & $+0.013$ & $+0.023$ \\
    Token-only router, 51M & L40S & $+0.014$ & $+0.006$ & $+0.023$ & -- & -- & -- \\
    \bottomrule
  \end{tabular}
\end{table*}